\documentclass[10pt,twocolumn,letterpaper]{article}

\usepackage[pagenumbers]{cvpr} %

\usepackage{lipsum} 
\newif\ifshowcomments
\showcommentsfalse

\newcommand{\TODO}[1]{[{\color{red}TODO:} #1]}  %

\renewcommand{\paragraph}[1]{\vspace{1mm}\noindent\textbf{#1}}

\usepackage{setspace}

\usepackage{siunitx}

\usepackage{booktabs}
\usepackage{colortbl}
\definecolor{rankfirst}{HTML}{9EC5EC}
\definecolor{ranksecond}{HTML}{DCEAF8}
\newcommand{\first}{\cellcolor{rankfirst}}
\newcommand{\second}{\cellcolor{ranksecond}}
\newcommand{\trainedmad}[1]{\textcolor{gray}{#1}}  %
\usepackage{multirow}
\usepackage{amssymb}
\newcommand{\cmark}{\ding{51}}
\newcommand{\xmark}{\ding{55}}
\usepackage{pifont}

\newcommand{\confmark}[2][gray]{\textcolor{#1}{\scalebox{0.8}{#2}}}

\newcommand{\method}{TimelyAD}
\newcommand{\am}[1]{{\color{Purple} \textbf{AM:} #1}}
\newcommand{\di}[1]{{\color{Green} \textbf{DI:} #1}}

\newcommand{\ba}[1]{{\color{Orange} \textbf{BA:} #1}}
\newcommand{\MT}[1]{{\color{Red} \textbf{MT:} #1}}
\newcommand{\na}[1]{{\color{Blue} \textbf{NA:} #1}}
\newcommand{\bi}[1]{{\color{Magenta} \textbf{BI:} #1}}
\ifshowcomments\else   %
  \renewcommand{\am}[1]{\unskip}\renewcommand{\di}[1]{\unskip}\renewcommand{\ba}[1]{\unskip}\renewcommand{\MT}[1]{\unskip}
  \renewcommand{\na}[1]{\unskip}\renewcommand{\bi}[1]{\unskip}\renewcommand{\TODO}[1]{\unskip}
\fi

\usepackage{capt-of}

\usepackage{listings}
\usepackage{multicol}
\usepackage{mdframed}
\newmdenv[middlelinewidth=1pt, backgroundcolor=green!3, innerleftmargin=0.5cm, innerrightmargin=0.5cm,
  roundcorner=15pt]{promptbox}
\lstdefinestyle{suppl}{basicstyle=\rmfamily\footnotesize, columns=fullflexible, keepspaces=true,
  breaklines=true, breakatwhitespace=true, frame=none, aboveskip=0pt, belowskip=0pt,
  extendedchars=true, literate={—}{{\textemdash}}1 {•}{{$\bullet$}}1}

\makeatletter
\g@addto@macro\normalsize{%
  \setlength\abovedisplayskip{5pt plus 2pt minus 1pt}%
  \setlength\belowdisplayskip{5pt plus 2pt minus 1pt}%
  \setlength\abovedisplayshortskip{1pt plus 2pt}%
  \setlength\belowdisplayshortskip{3pt plus 2pt minus 1pt}}
\makeatother
\usepackage{caption}
\definecolor{cvprblue}{rgb}{0.21,0.49,0.74}

\newif\ifsupponly
\supponlyfalse

\ifsupponly\usepackage{xr-hyper}\usepackage{refcount}\fi
\usepackage[pagebackref,breaklinks,colorlinks,allcolors=cvprblue]{hyperref}
\hypersetup{pdftitle={TimelyAD: Audio Description Generation with Spoken-Time Awareness},
  pdfauthor={Balaji Darur; Divy Kala; Amanmeet Garg; Makarand Tapaswi}}
\ifsupponly\AtBeginDocument{\input{main_refs_cites}}\fi  %

\def\confName{CVPR}
\def\confYear{2027}

\title{\texorpdfstring{\raisebox{-0.205\height}{\includegraphics[height=1.15em]{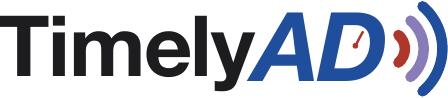}}}{TimelyAD}\,\,
Audio Description Generation with Spoken-Time Awareness}

\author{
Balaji Darur$^{1*}$ \hspace{0.5cm}
Divy Kala$^{1*}$ \hspace{0.5cm}
Amanmeet Garg$^2$ \hspace{0.5cm}
Makarand Tapaswi$^1$ \\
$^1$CVIT, IIIT Hyderabad, India \hspace{0.5cm}
$^2$Amazon Prime Video, Seattle \hspace{0.5cm}
{\small $^*$Equal contribution} \\
{\small \url{https://katha-ai.github.io/projects/timelyad/}}
}

\begin{document}

\ifsupponly\else
\twocolumn[{%
\renewcommand\twocolumn[1][]{#1}%
\maketitle
\centering
\vspace{-6mm}  %
\includegraphics[width=\textwidth]{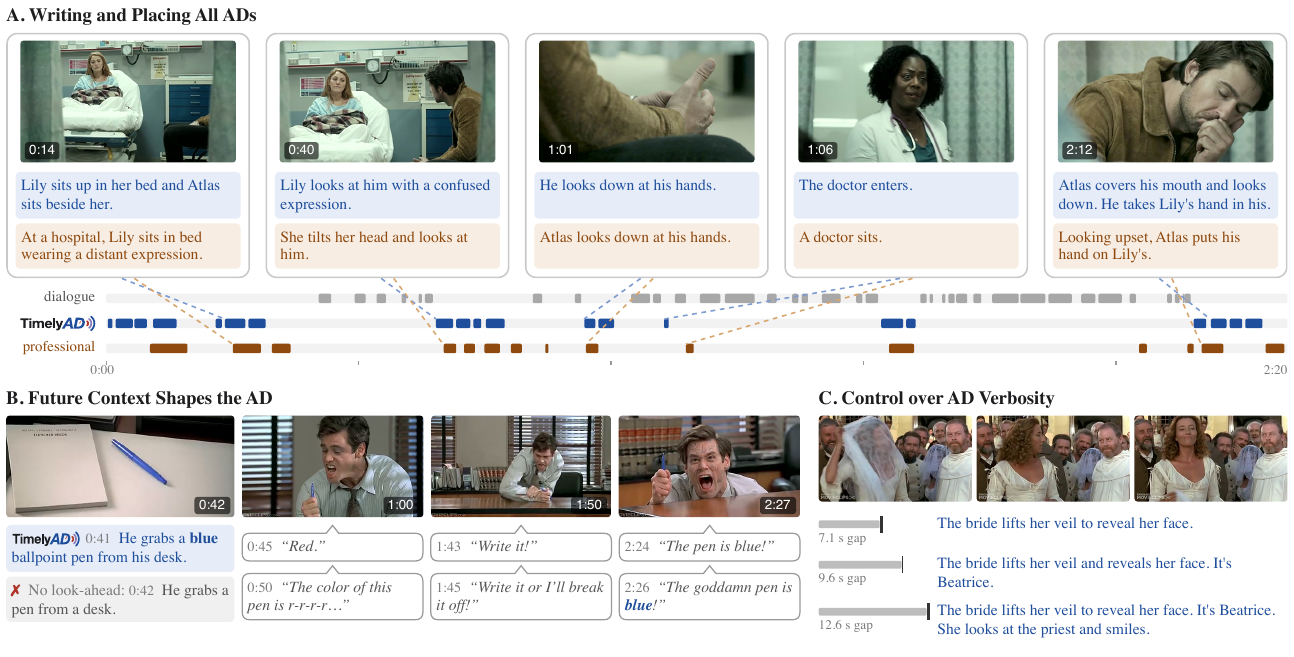}
\vspace{-6mm}
\captionof{figure}{\textbf{\textit{\method{}} writes all Audio Descriptions (ADs) of a few-minute video without ground-truth AD timings while estimating the duration of each AD token.}
We highlight some interesting facets:
\textbf{A.}~For a 2.3 minute video of \textit{It Ends with Us},
\method{} generates ADs (blue) in the silences between dialogue (grey), mimicking the professional ADs (brown).
\textbf{B.}~In \textit{Liar Liar}, the main character Fletcher is unable to lie!
Like professionals, \method{} generates an AD highlighting the pen's \textit{blue} color, which is important to appreciate the comedy in the subsequent shots as he tries to call it red.
Without access to the full video context (no look-ahead) AD generation ignores the color.
\textbf{C.}~\method{} allows controlling verbosity by changing the timestamp when the next dialogue line appears. As the gap increases, we see coherent continuations such as the name of the bride and her reaction.}
\label{fig:teaser}
\vspace{8mm}
}]

\begin{abstract}
Audio descriptions (ADs) let blind and low-vision audiences follow a film by narrating what is on screen in the pauses between dialogue.
A good AD is not only accurate, but is also well placed.
It is heard close to the moment it describes, and ends before the next dialogue line begins.
Until recently, most methods assumed knowledge of \textit{when} each AD is spoken and saw only few seconds of video around it.
Instead, professional describers decide when each description is spoken, and what is described with a sense of how long it takes to say.
We present \emph{\method{}}, a model that writes all the ADs of a few-minute video in a single sequence while keeping the full video, its timestamped dialogue, and the earlier ADs in context.
Thus, it jointly decides \textit{what} to describe, \textit{when} to speak, and \textit{how} to say it in the available time.
\method{} achieves time-awareness by predicting special time-budget tokens that estimate the time-to-next-dialogue before every AD word.
While other methods trade-off talking over dialogue against speaking less, \method{} strikes the best balance between the two.
The time constraint also improves AD content for both segment- and video-level evaluation and
\method{} sets a new state-of-the-art on CMD-AD and REFRAMED, achieves the best zero-shot results on MAD-Eval,
and is competitive with proprietary frontier models on MTG-AD.
\end{abstract}

\section{Introduction}
\label{sec:intro}

Audio descriptions (ADs) narrate the key visual content in movies and TV shows between dialogue gaps, without talking over them.
Such ADs help blind and low vision (BLV) audiences follow the story and appreciate the visuals~\cite{snyder2014visual}.
Writing ADs means simultaneously deciding \textit{what} visual details to describe, \textit{when} to write them, and \textit{how} to phrase them.
Each decision constrains the other two~\cite{holsanova2022cognitive}.

Automatic AD generation has made steady progress under the trimmed-clip setup of early AD datasets~\cite{rohrbach2015mpiimd, torabi2015mvad, rohrbach2017lsmdc}.
Typically, a description is generated for a few-second clip trimmed to the duration of the ground-truth AD~\cite{han2023autoad, han2024autoad3, xie2024autoadzero}.
This limits both generation and evaluation.
For \underline{generation}, the ground-truth supplies the \textit{when}, and the model sees only a few seconds of video.
However, writing ADs is a holistic task where describers write for the whole story and not for isolated moments.
For \underline{evaluation}, two professional describers may write at different moments, pick different details, and phrase them differently.
Thus, a valid AD may score poorly against the single reference of its clip.
Further, if a model also decides \textit{when}, a reference may not exist at that moment, making evaluation challenging~\cite{kala2025adqa}.
To correct this, the past year has seen a shift towards few-minute videos for generation and evaluation, where the model also decides when to describe~\cite{kala2025adqa, sterner2026reframed, venugopalan2026mindgap, gupta2026cue2narrate, sterner2026whatwhenhow}.

Professional describers decide \textit{what}, \textit{when}, and \textit{how} together, with the whole scene in view.
Imagine a scene where a woman slips a gun into her handbag, and the describer has only two seconds before the next dialogue line.
``She hides a gun in her bag'' fits, but ``The woman glances around, then slides a small silver pistol into her leather handbag'' does not.
Thus, the available time decides \textit{what} details are kept and \textit{how} they are phrased.
What details are worth keeping, in turn, often depends on what happens later.
In \textit{Liar Liar} (\cref{fig:teaser}B), Fletcher picks up a pen.
That it is \textit{blue} seems unimportant until moments later, when the scene shows him being unable to call it red.
A describer who \textit{looks ahead} mentions the color, and if the current \textit{dialogue gap} is too short, waits for a longer one.
This requires knowing the upcoming gaps as the AD cannot be far from its visual as
that would mislead the audience.
Therefore, writing good ADs requires considering the whole video, the dialogue, and knowing how long each AD takes to say.

Towards this timely objective, we propose a context- and time-aware approach, \textbf{\method{}}.
Recent methods write each AD relying on a short window of the video~\cite{gupta2026cue2narrate, spravil2026strad} or prompt frontier models without specific training~\cite{sterner2026whatwhenhow, venugopalan2026mindgap}.
In contrast, \method{}
is the first model trained on professional ADs
to generate a complete AD script for a few-minute video, leveraging full visual and dialogue context while learning how long descriptions take to speak.

We design \method{} as a two-stage approach inspired by training-free methods~\cite{xie2024autoadzero, xie2025shotbyshot, zhang2024mmnarrator}.
First, a large VLM generates \textit{dense descriptions}: a timestamped, character-aware account of every video shot, that converts video into text.
Then, a small AD writer ingests the full dense descriptions, frames from dialogue gaps, and the timed dialogue,
\textbf{generating every AD of the video in a single sequence} by placing them between dialogue lines (\cref{fig:teaser}A).
Current models tend either to talk over the dialogue or leave much of the available time gap unused~\cite{braun2025aiad, venugopalan2026mindgap}.
To give the writer a sense of spoken time, 
\method{} learns to predict the \textit{time-to-next-dialogue} as it writes each word of the AD.

\method{} sets a new state of the art on
CMD-AD~\cite{han2024autoad3} and
REFRAMED~\cite{sterner2026reframed}, and
is best zero-shot on MAD-Eval~\cite{han2023autoad}.
On Mind the Gap AD (MTG-AD)~\cite{venugopalan2026mindgap}, it is competitive with proprietary frontier models while using much smaller open models.
We observe that seeing the full video is important
as when the writer does not look ahead, its performance drops consistently.
Accounting for spoken time makes the AD length fit (more often) within the available time.
When AD timings are given, it improves the descriptions on CMD-AD captioning metrics. 
When the model chooses its own timings, it places ADs close to where professional describers put them.
Time-awareness also offers some control over verbosity, which matters because BLV audiences differ in how much detail they want~\cite{jiang2024context, natalie2024customization}.

In summary, our contributions are:
\begin{itemize}
\item \method{}, a two-stage AD model that writes the full AD script for a few-minute video in a single generation sequence,
with the whole video and its timestamped dialogue as input.
\item The first trained AD model that accounts for spoken time.
This lets \method{} fit ADs within the dialogue gap,
place them closer to where professional describers add them,
reduce talking over dialogue without speaking less, 
and phrase ADs better when given AD timings.
\item A thorough evaluation of AD generation on few-minute videos sets a new state-of-the-art on two movie datasets~\cite{han2024autoad3, sterner2026reframed}, is best zero-shot on another~\cite{soldan2022mad}, and competitive to frontier models on YouTube videos~\cite{venugopalan2026mindgap}.
\end{itemize}

\section{Related Work}
\label{sec:related}

\textbf{AD datasets.}
The pioneering MPII-MD~\cite{rohrbach2015mpiimd}, M-VAD~\cite{torabi2015mvad}, and LSMDC~\cite{rohrbach2017lsmdc} showed that professional ADs as a rich, scalable source of video descriptions, pairing each AD with a few-second clip.
Follow-up work added character identity~\cite{rohrbach2017grounded, pini2019mvadnames, park2020fillin}.
MAD~\cite{soldan2022mad} scaled ADs to full-length movies via AudioVault, a directory of audio descriptions for movies and TV shows.
It was later cleaned into MAD-v2~\cite{han2023autoad} and recently professionally re-timecoded as MAD-v3-eval~\cite{sterner2026reframed}.
CMD-AD~\cite{han2024autoad3}, TV-AD~\cite{xie2024autoadzero}, and Cinepile-AD~\cite{ye2025focusedad} expanded to movie scenes and TV episodes.
Movie101~\cite{yue2023movie101, yue2025movie101v2} and Andha-Dhun~\cite{chakraborty2026andhadhun} supported Chinese and Hindi ADs.
Recent benchmarks feature untrimmed, multiple minute videos:
REFRAMED~\cite{sterner2026reframed}, 
StrAD~\cite{spravil2026strad}, 
LongLSMDC~\cite{gupta2026cue2narrate} (not public yet), and
MTG-AD~\cite{venugopalan2026mindgap}.
Our evaluation is focused on multi-minute CMD-AD, REFRAMED, MTG-AD and full movies MAD-Eval.

\paragraph{Deciding \textit{what} and \textit{how}.}
Most AD generation methods follow the traditional trimmed-clip setup, where the AD interval is given and the model focuses on generating the AD.
Some methods use only the frames within the interval~\cite{han2024autoad3, deganutti2025dantead, xie2024autoadzero}, while others use additional context, such as previous ADs and subtitles~\cite{han2023autoad, han2023autoad2, ye2025focusedad, fang2026read, chu2024llmad}, 
ADs and subtitles retrieved from earlier in the movie~\cite{wang2024locomad}, or the movie script~\cite{park2025narrad}.
Other works look beyond the interval to capture longer-range visual context~\cite{lin2024movieseq, wang2025uniad, raajesh2024micap, fang2025distinctad}, neighbouring shots~\cite{xie2025shotbyshot}, or a visual memory of the movie~\cite{zhang2024mmnarrator}. 
CoherentAD~\cite{khandelwal2025coherentad} selects among AD candidates to improve coherence, while StoryTeller~\cite{hahm2026storyteller} describes each clip using a narrative memory of verified story facts.
While the AD content improves, they assume \textit{when} to describe is known.

\paragraph{Towards \textit{what}, \textit{when}, and \textit{how}.}
Few approaches decide when to describe.
Early systems insert ADs using heuristics~\cite{wang2021tiresias, ye2024mmad}.
AutoAD-II~\cite{han2023autoad2} classifies each pre-extracted dialogue gap as needing an AD or not, while CA$^3$D~\cite{lee2025nowyouseeme} detects AD events from visual features, ignoring the dialogue.

Recent methods adopt multi-minute videos and connect content with timing (\cref{tab:related}).
Cue2Narrate~\cite{gupta2026cue2narrate} first predicts the time slot for each AD, and
then writes it with a separately trained model using the frames of its event.
Parallel work StrAD~\cite{spravil2026strad} generates ADs in a streaming manner.
However, this limits applicability to scripted media that requires full-video context. Moreover, without access to future dialogue, it cannot determine the gap to the next dialogue.
Contemporaneous work proposes
an elegant constrained optimization over \textit{what}, \textit{when}, and \textit{how} (WWH), solved with an integer program across a scene over LLM-generated descriptions and their compressions~\cite{sterner2026whatwhenhow}.
Another contemporaneous work Mind the Gap (MTG) prompts nine frontier models and shows most talk over dialogue while some write shorter descriptions~\cite{venugopalan2026mindgap}.

In contrast, \method{} is trained on professional ADs, writes every AD with the whole video and its dialogue in context, and learns how long each AD takes to say.

\paragraph{Length or duration control.}
Text generation can be fit to a target length by giving an embedding or positional encoding of the desired or remaining length~\cite{deng2020lcic,nitta2024lencap,kikuchi2016length,takase2019positional},
or through special tokens that count down the words~\cite{song2025hansel}.
In automatic dubbing, translations are aligned in time with the source speech by predicting the word/phoneme duration and calculating remaining time~\cite{wu2023videodubber,pal2023isochronous}.
However, ADs do not have a target length and the next dialogue line acts as an upper bound on the duration.
Short gaps require short ADs, but long gaps  do not always have long ADs.
\method{} tracks the time-to-next-dialogue as it writes ADs and learns from professional ADs to use gaps effectively.

\begin{table}[t]
\centering
\small
\tabcolsep=0.5mm
\newcommand{\gr}[1]{{\color{gray}\footnotesize#1}}
\caption{\textbf{Comparison of TimelyAD with recent AD methods:}  Cue2Narrate~\cite{gupta2026cue2narrate}, StrAD~\cite{spravil2026strad}, WWH~\cite{sterner2026whatwhenhow}, and MTG~\cite{venugopalan2026mindgap} (published at NeurIPS-DB, Dec2026).
Methods that write using a short window cannot look ahead while methods that prompt pretrained models do not learn from professional ADs. TimelyAD does both.\\
{\footnotesize $\sim$: spoken time is approximated with a fixed speaking rate.\\
$^\ast$: the training-free variant assumes a fixed speaking rate.}
}
\vspace{-2mm}
\resizebox{\columnwidth}{!}{%
\begin{tabular}{@{}lccccc@{}}
\toprule
 & C2N & StrAD & WWH & MTG & Ours \\ [-4pt]
 & \gr{EMNLP} & \gr{arXiv} & \gr{arXiv} & \gr{arXiv} & \\ [-4pt]
 & \gr{Oct26} & \gr{Aug26} & \gr{Sep26} & \gr{Oct26} & \\
\midrule
Couples \textit{what}/\textit{when}/\textit{how} & \xmark & \cmark & \cmark & \cmark & \cmark \\
Writer sees future video, dialogue    & \xmark & \xmark & \cmark & \cmark & \cmark \\
Trained on professional ADs       & \cmark & \cmark & \xmark & \xmark & \cmark \\
Uses open models    & \cmark & \cmark & \cmark & \xmark & \cmark \\
Learns spoken time          & \xmark & \xmark$^\ast$ & $\sim$ & $\sim$ & \cmark \\
\bottomrule
\end{tabular}
}
\vspace{-1mm}
\label{tab:related}
\end{table}

\section{Method}
\label{sec:method}

\begin{figure*}[t]
\centering
\includegraphics[width=0.95\linewidth]{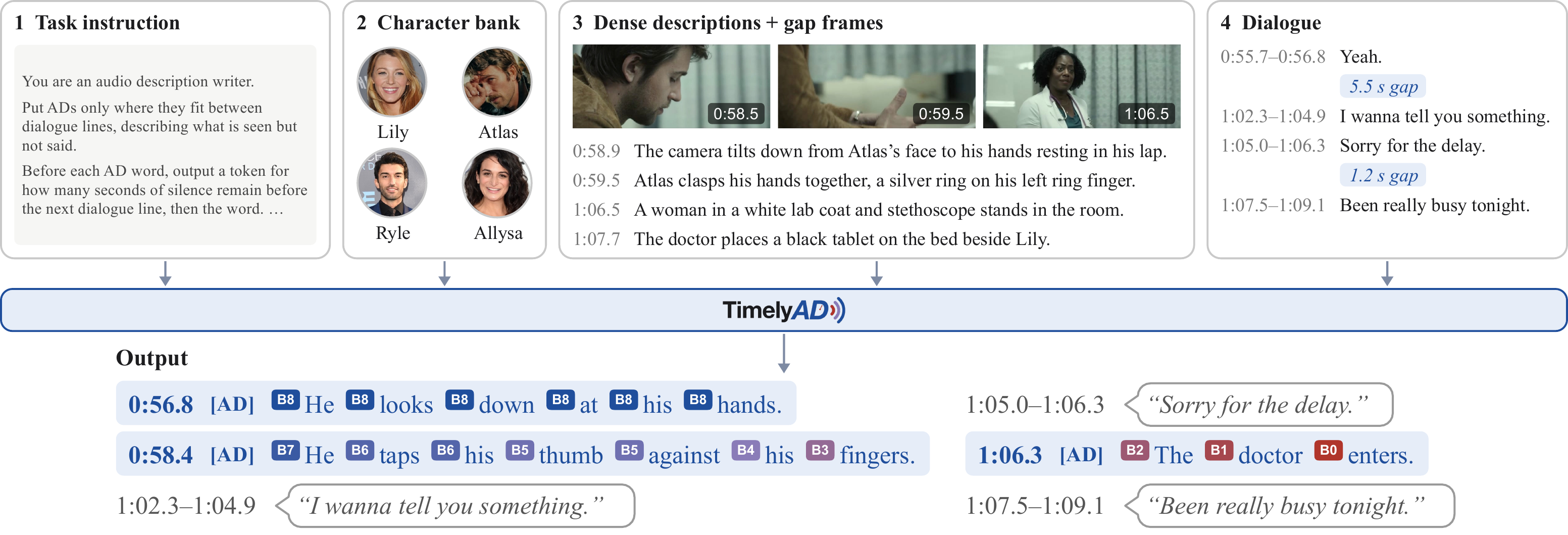}
\vspace{-2mm}
\caption{\textbf{Method overview.}
\method{} receives
(i)~a task instruction,
(ii)~a character bank,
(iii)~dense descriptions of every shot interleaved with frames sampled from the dialogue gaps, and 
(iv)~the timed dialogue.
It writes the entire AD script of the video in a single generation sequence, interleaving the given dialogue lines with the predicted ADs. 
\method{} keeps track of time by predicting a \textit{time-budget token} before every word indicating the \textit{time-to-next-dialogue}.
\texttt{B8} means $>$ \SI{4}{\second},
\texttt{B7} means $3.5$ to \SI{4}{\second}, and 
\texttt{B0} means $<$ \SI{0.5}{\second}).
On this example from \textit{It Ends with Us}~\cite{sterner2026reframed}, we observe ADs with time-budget tokens interleaved with dialogue, filling the two gaps shown in dialogue (top right). 
The ADs are phrased to fit gaps, as in the 1.2\,s gap before ``Been really busy tonight.''.}
\label{fig:method}
\end{figure*}

Given a video of few minutes, its timestamped dialogue, and a character bank,
\method{} writes all ADs of the video in one sequence,
jointly deciding \textit{what}, \textit{when}, and \textit{how}.
\method{} works in two stages.
First, the video is turned into dense descriptions for every shot using a frozen VLM (\textit{perception} model).
Next, a fine-tuned VLM, the \textit{AD writer}, ingests dense descriptions, timestamped dialogue, video frames within the dialogue gaps, and the character bank
to generate time-aware ADs interleaved with copied dialogue lines (see \cref{fig:method}).

\paragraph{Problem setup.}
Let the video $V$ have duration $T$.
A character bank $\mathcal{C}$ contains a portrait and the name of each main character in $V$.
The video's dialogue is denoted as $\mathcal{D} = \{d_j\}_{j=1}^{J}$, where dialogue line $d_j$ is spoken from $d_j^s$ to $d_j^e$.
Following WWH~\cite{sterner2026whatwhenhow},
the dialogue gaps:
\begin{equation}
\mathcal{G} = \cup_{j=0}^{J} \, [d_j^e, d_{j+1}^s] \,\, \mbox{ where } \,\, d_0^e {=} 0, \,\, d_{J+1}^s {=} T,
\end{equation}
are the times at which AD narration is permitted.

We denote the set of output ADs as $\mathcal{A} = \{a_i\}_{i=1}^{N}$, ordered by start time.
Each AD $a_i$ is a sequence of words $a_i^W = (w_{i1}, \ldots, w_{in_i})$ that starts at $a_i^s$ and ends at $a_i^e = a_i^s + \tau(a_i^W)$.
Here, $\tau(\cdot)$ is a text-to-speech model that maps a word sequence to the time needed to speak it.
Each AD must lie within a single dialogue gap, ADs must not overlap each other, and a gap may hold zero or more ADs:
\begin{equation}
[a_i^s, a_i^e] \subseteq \mathcal{G} \,\, \forall i \,\, \mbox{ and } \,\, a_i^e \leq a_u^s \,\, \forall (i < u).
\end{equation}
Free-form AD generation is challenging as the number of ADs is unknown.
For each AD, the word sequence $a_i^W$ answers both \textit{what}, the details that are described, and \textit{how} they are phrased, and the start/end times $[a_i^s, a_i^e]$ answer \textit{when}.

\subsection{Preparing \method{} Context}
\label{sec:method_cues}

A direct approach is to give the video frames directly to the AD writer model,
similar to prompted frontier VLMs~\cite{venugopalan2026mindgap}.
Instead we follow a two-stage generation pipeline, popular with smaller open models~\cite{xie2024autoadzero, xie2025shotbyshot},
which separate \textit{seeing} the video from \textit{writing} the ADs.

\paragraph{Dense descriptions.}
A frozen perception VLM describes each video shot with a separate call, writing the visual events with their timestamps.
The VLM uses frames from neighboring shots for context and previously generated descriptions to maintain continuity.
For character naming, we follow AutoAD-Zero~\cite{xie2024autoadzero} where faces are matched to the character bank $\mathcal{C}$ and marked in the frames for description.
This results in a timestamped, character-aware dense description of what is seen in the video.
The prompt and an example are in \cref{sec:app_dd_ex}, \cref{app:prompts} in the supplement.

\paragraph{Gap frames.}
Dense descriptions are still summaries and may inadvertently omit a precise detail needed for an AD.
Therefore, we include frames sampled from the dialogue gaps $\mathcal{G}$ as part of input context.
We extend each gap duration by 25\% on both sides as ADs often describe parts of the video shortly before/after they are
spoken~\cite{sterner2026reframed, gupta2026cue2narrate}.

\paragraph{Dialogue}
is an important input to the context as it
(i)~provides the scaffold to align ADs in time, and
(ii)~furthers the narrative along with the visuals.
Specifically, we provide each dialogue line along with start and end timestamps.

\paragraph{Character bank}
$\mathcal{C}$ is provided to the AD writer model in case of missed names in dense descriptions.

\paragraph{Overall input context}
consists of the task instruction, character bank, dense descriptions interleaved with gap frames (that include burnt timestamps) and dialogue (\cref{fig:method}).

\subsection{\method{}: Writing ADs}
\label{sec:method_writer}

We fine-tune a smaller VLM (AD writer) to generate the full AD script interleaved with dialogue lines.
AD lines include the start time and dialogue lines include both start and end timestamps.
Copying the dialogue lines anchors the model in time, and writing all ADs in one sequence lets each AD build on the earlier ones.
Note, as the whole video is provided as input, the AD writer can look ahead and describe what it sees now depending on what happens later.

\paragraph{Time-budget tokens.}
While knowing when a dialogue gap ends is useful, it does not indicate whether an AD fits in it.
This depends on how long it takes to narrate the words.
Professional describers note the time available for each gap, and accordingly decide what to describe, when, and how to phrase it~\cite{remael2015adlab}.
We give our model the same capability to plan ADs.
Before every word $w_{ik}$, we emit a \textit{time-budget token} indicating the \textit{time-to-next-dialogue} if $w_{ik}$ is spoken.
For AD $a_i$ in gap $[d_j^e, d_{j+1}^s]$, the time left is: %
\begin{equation}
t_{ik} = d_{j+1}^s - ( a_i^s + \tau(w_{i1} \ldots w_{ik}) ).
\label{eq:budget}
\end{equation}
We quantize this into $K+1$ buckets $\beta_{ik} = q(t_{ik})$ and generate a \textit{time-budget token} $\beta_{ik} \in \{B_0, \ldots, B_K\}$.

As the AD generation proceeds, the tokens count down, and the model plans how long the remaining AD takes before writing it.
If a gap holds multiple ADs, they all count down to the same dialogue line.
We observe that the budget can shape \textit{what} is said and \textit{how}.
Unlike a word limit in the prompt~\cite{venugopalan2026mindgap}, the budget follows speaking time and is updated after every word.

\paragraph{Learning the budget.}
We format ground-truth professional ADs to include budget tokens based on the dialogue gaps and time taken to speak the AD words.
When word-level timings are not available, we use a text-to-speech model to estimate them.
The AD model is LoRA fine-tuned to generate the entire transcript (ADs with time-budget tokens interleaved with dialogue) using the standard cross-entropy loss.

\subsection{Inference Strategies}
\label{sec:method_inference}
In \underline{\textit{free-form}} generation, \method{} generates the entire AD script implicitly determining the number of ADs $N$, \textit{when} to say them (start times $a_i^s$), and their content (\textit{what}, \textit{how}).
This is a realistic setup making \method{} applicable to new videos that do not have ground-truth AD timing slots.

Many prior methods follow the trimmed-clip setup, where models generate $N$ ADs independently, ingesting trimmed videos around $[a_i^s, a_i^e]$.
To compare with such methods, we suggest a \underline{\textit{given-time}} strategy that uses teacher forcing for the dialogue and the AD start times $a_i^s$, while generating the word sequences $a_i^W$ for exactly $N$ ADs.
Our model benefits from access to previously generated ADs, but unlike trimmed-clip approaches, risks generating longer ADs as the end time $a_i^e$ is not known.
For both, predicted budget tokens are discarded to obtain final ADs.

\section{Experiments}
\label{sec:experiments}
\subsection{Setup}
\label{sec:exp_setup}

\paragraph{Datasets.}
We train \method{} on CMD-AD~\cite{han2024autoad3} (8,023 training videos, 1,329 movies) and test on its eval split (591 videos, 98 movies).
We also evaluate this model (zero-shot) on MAD-Eval~\cite{han2023autoad}, 10 full movies that are processed in windows of about two minutes (\cref{sec:app_full_movies} in the supplement).
We also train on REFRAMED~\cite{sterner2026reframed} (1,836 train excerpts, 186 movies),
and evaluate on its challenge set of 10 movies.
Further, we evaluate whether \method{} generalizes to Youtube videos from MTG-AD~\cite{venugopalan2026mindgap} that has 101 test videos (97 available).
We evaluate the CMD-AD model zero-shot or fine-tune it on about 90\% of the MTG-AD development videos (279/313), keeping others as validation.

\paragraph{Evaluation settings and metrics.}
Corresponding to inference modes (\cref{sec:method_inference})
we evaluate two settings.
In \underline{\textit{segment-level}} evaluation, popular among previous work,
the ground-truth (GT) AD time slots are known and generated ADs are compared against their reference.
This corresponds to our \textit{given-time} strategy.
We report CIDEr~\cite{vedantam2015cider}, ROUGE-L~\cite{lin2004rouge}, Recall~\cite{han2023autoad2}, and
ADQA accuracy that measures how well an LLM answers questions about the video using generated ADs~\cite{kala2025adqa}.
In \underline{\textit{video-level}} evaluation, ADs are generated in \textit{free-form} mode and the model also decides when to describe.
We report dense video captioning CIDEr at tIoU 0.3 (DVC@0.3)~\cite{krishna2017densecap} and ADQA accuracy.

On REFRAMED, evaluation is at a video-level.
CIDEr and METEOR~\cite{banerjee2005meteor} compare the generated and reference ADs in each dialogue gap,
SODA-M / SODA-T~\cite{fujita2020soda} align them in order,
and QEval / QEval-T score how many questions an LLM answers correctly using the generated ADs.

On MTG-AD, an LLM judge scores what the ADs say:
\emph{Prioritization}, the share of ADs that describe salient visual events;
\emph{No Redundancy}, the share that do not repeat what can already be heard;
and \emph{Timeliness}, the time between each AD and the visual event it describes.
\emph{On-Screen Text} is the share of words shown on screen that the ADs or the dialogue convey.
For timing metrics, each AD is narrated using TTS at a fixed 1.2$\times$ speed.
\emph{Audio Overlaps} is the time AD and speech play together,
\emph{Audio Coverage} is the AD's speaking time divided by the total dialogue gaps, and
\emph{Avg.\ Silence} is the mean length of the silences left.
Finally, the judge rates each full AD script against the human AD on the four 1--5 scales of VideoA11y~\cite{li2025videoa11y}:
\emph{Descriptive}, \emph{Objective}, \emph{Accurate}, and \emph{Clear}.
Since MTG used two judges (Gemini-2.5-Flash and Gemini-3.5-Flash), with the latter also evaluating its own predictions,
we use Gemini-3.8-Flash as a unified judge and recompute all metrics.

\paragraph{Implementation details.}
By default, the perception model is Qwen3.8-27B~\cite{qwen38_27b}.
The AD writer is Qwen3.5-4B~\cite{qwen35}, fine-tuned with LoRA (rank 32)~\cite{hu2022lora}.
REFRAMED provides the time at which each word of a ground-truth AD is spoken while
CMD-AD gives only the start and end time, so we obtain word-level timings using a text-to-speech model. %
We choose $K {=} 8$ time buckets of width \SI{0.5}{\second} ($B_0$: at most \SI{0.5}{\second} left, \ldots, $B_8$: over \SI{4}{\second}),
as most ground-truth ADs take at most \SI{4}{\second} to speak.
Further details are in \cref{sec:app_impl_details}.

\subsection{Main Results}
\label{sec:exp_main}

\begin{table*}[t]
\centering
\renewcommand{\arraystretch}{0.9}
\scriptsize
\tabcolsep=0.9mm
\caption{\textbf{Main results on CMD-AD and MAD-Eval.}
\emph{Perception}: model that does visual processing, \emph{Writer}: model that writes the AD.
\emph{Full video} indicates whether the method sees the whole video (\cmark), AD interval and surroundings (\xmark), or streamed video in few-second chunks ($\sim$).
We compare models trained on CMD-AD and evaluated zero-shot on MAD-Eval.
DistinctAD and READ train on the MAD-v2-Named training set and are in gray.
Best and second-best are marked among zero-shot methods.
R-L: is ROUGE-L.
$^*$ metrics computed by us based on predictions shared by authors.
$^\dagger$ is score reported by Cue2Narrate~\cite{gupta2026cue2narrate}.}
\vspace{-3mm}
\begin{tabular}{l lllc ccccc ccc}
\toprule
& & & & & \multicolumn{5}{c}{CMD-AD} & \multicolumn{3}{c}{MAD-Eval Zero-shot} \\
\cmidrule(lr){6-10}\cmidrule(l){11-13}
& & & & & \multicolumn{3}{c}{Segment-level} & \multicolumn{2}{c}{Video-level} & \multicolumn{3}{c}{Segment-level} \\
\cmidrule(lr){6-8}\cmidrule(lr){9-10}\cmidrule(l){11-13}
& Method & Perception & Writer & Full video & CIDEr & R-L & ADQA & DVC@0.3 & ADQA & CIDEr & R@5/16 & R-L \\
\midrule
1 & AutoAD-II~\cite{han2023autoad2} \confmark{ICCV'23} & CLIP-B32 & GPT-2 & \xmark & 13.5 & -- & -- & -- & -- & 19.5 & 51.3 & 13.4 \\
2 & AutoAD-III~\cite{han2024autoad3} \confmark{CVPR'24} & EVA-CLIP & LLaMA2-7B & \xmark & 25.0 & 15.0$^*$ & 60.83$^*$ & -- & -- & 24.0 & 52.8 & -- \\
3 & AutoAD-Zero~\cite{xie2024autoadzero} \confmark{ACCV'24} & VideoLLaMA2-7B & LLaMA3-8B & \xmark & 17.7 & 11.7$^*$ & 58.63$^*$ & 10.1$^\dagger$ & -- & 22.4 & 47.0 & 14.4$^*$ \\
4 & DistinctAD~\cite{fang2025distinctad} \confmark{CVPR'25} & CLIP-AD-B16 & LLaMA3-8B & \xmark & 22.7 & -- & -- & -- & -- & \trainedmad{27.3} & \trainedmad{56.0} & \trainedmad{17.3$^*$} \\
5 & UniAD~\cite{wang2025uniad} \confmark{CVPR'25} & CLIP-L14 & LLaMA2-7B & \xmark & 21.8 & 13.5$^*$ & -- & -- & -- & 28.2 & 54.9 & 17.1$^*$ \\
6 & Shot-by-Shot~\cite{xie2025shotbyshot} \confmark{ICCV'25} & Qwen2-VL-7B & LLaMA3-8B & \xmark & 26.3 & 13.2$^*$ & 64.27$^*$ & -- & -- & 25.0 & 50.6 & 14.7$^*$ \\
\midrule
7 & READ~\cite{fang2026read} \confmark{arXiv, Jun26} & Qwen3-VL-8B & Qwen3-VL-8B & \xmark & 33.7 & 17.5 & -- & -- & -- & \trainedmad{40.0} & \trainedmad{61.7} & \trainedmad{20.8} \\
8 & Cue2Narrate (C2N)~\cite{gupta2026cue2narrate} \confmark{EMNLP, Oct26} & Qwen3-VL-8B & Qwen3-VL-8B & \cmark & 25.1 & -- & -- & 11.5 & -- & -- & -- & -- \\
9 & TimelyAD & Qwen3-VL-8B & Qwen3-VL-8B & \cmark & 33.99 & 17.14 & 63.42 & 15.71 & 59.12 & 31.5 & 53.2 & 16.5 \\
\midrule
10 & StrAD-FT~\cite{spravil2026strad} \confmark{arXiv, Aug26} & Qwen3.5-4B & Qwen3.5-4B & $\sim$ & 36.3 & 17.8$^*$ & 65.19$^*$ & 10.15$^*$ & 58.74$^*$ & 24.9 & 54.8 & -- \\
11 & TimelyAD & Qwen3.5-4B & Qwen3.5-4B & \cmark & 36.92 & 17.86 & 65.72 & 16.12 & 61.58 & 33.9 & 55.2 & 16.8 \\
\midrule
12 & TimelyAD [main model] & Qwen3.8-27B & Qwen3.5-4B & \cmark & \first 44.58 & \first 19.14 & \second 66.78 & \first 18.94 & \second 63.21 & \second 39.6 & \second 57.4 & \second 18.1 \\
13 & TimelyAD & Qwen3.8-27B & Qwen3.5-9B & \cmark & \second 44.48 & \second 19.13 & \first 68.59 & \second 18.86 & \first 64.61 & \first 41.5 & \first 57.5 & \first 18.2 \\
\bottomrule
\end{tabular}
\label{tab:main_both}

\end{table*}

We compare \method{} with previous AD methods, including the most recent ones across 4 datasets.
These methods are evaluated in two settings segment-level and video-level.
\colorbox{rankfirst}{Best} and \colorbox{ranksecond}{second best} results are shaded.

\paragraph{Video-level \vs~segment-level.}
\cref{tab:main_both} reports results on CMD-AD and MAD-Eval.
Methods marked \xmark{} follow the trimmed-clip setup: they are given the start and end time of every AD and center their visual input on/around that interval.
Thus, the number of ADs, placement, and length are known in advance.
Importantly, the interval points them to a subset of frames worth describing.
However, these cannot be applied to new videos without AD time slots and have narrow practicability.
Methods marked \cmark{}, including \method{}, read the whole video.
In segment-level evaluation, \method{} receives less information than other methods---the number of GT ADs and their start time is known, but not their end time.
In video-level evaluation, AD timings are not given, and models predict when to write.

\paragraph{Results summary.}
We refer to \method{} as Qwen3.8-27B for perception and Qwen3.5-4B as writer (\cref{tab:main_both}, row 12).
We also report results on Qwen3.5-9B as the writer (row 13).
On CMD-AD, the main model or 9B-variant ranks first on every metric.
The main model's segment-level CIDEr (44.58) is +8.3 points over StrAD-FT and +10.9 over READ.
On CMD-AD, video-level is supported only by Cue2Narrate and StrAD.
Our main model achieves +7.4 DVC@0.3 over Cue2Narrate and +4.5 ADQA over StrAD-FT.
We cannot compare WWH and MTG as they evaluate only on their own datasets (\cref{tab:reframed,tab:mtg1col_g38}).

Like others, we evaluate \method{} in a zero-shot way on MAD-Eval and achieve highest scores among all other models relying on CMD-AD training.
READ~\cite{fang2026read} trains on MAD-v2-Named~\cite{han2023autoad}, about 3$\times$ CMD-AD's size, and has higher R@5/16 and ROUGE-L.
Yet, \method{} achieves comparable CIDEr to READ (row 12: 39.6 \vs~row 7: 40.0).

\paragraph{Matched perception and language models.}
As shown in \cref{sec:app_perception},
larger perception models steadily improve metrics.
Thus, we train \method{} on different base models for fair comparisons with baselines.
\cref{tab:main_both} (row 11) shows that using \underline{Qwen3.5-4B} (as perception), \method{} is slightly higher in segment-level metrics than StrAD-FT.
In the harder setting of video-level evaluation, 
\method{} scores +6 DVC@0.3 and +2.8 ADQA over StrAD-FT.
Unlike segment-level CIDEr, DVC also depends on the placement of each AD, which suggests \method{}'s advantage lies in correctly placing ADs
(\cref{sec:exp_analysis} supports this).
On MAD-Eval Zero-Shot, \method{} shows a large improvement of +9.0 CIDEr over StrAD-FT, even under segment-level evaluation.
Even though the two are close on CMD-AD, TimelyAD appears to generalize better.
One difference is that each AD is written with visual context from a two-minute window, while StrAD-FT sees only a few seconds of video from the AD interval.

With \underline{Qwen3-VL-8B}~\cite{bai2025qwen3vl} as the base model (used by READ and Cue2Narrate (C2N), rows 7, 8), \method{} (row 9) achieves +8.9 CIDEr and +4.2 DVC@0.3 over C2N.
This is likely because C2N first predicts when each AD is spoken and then writes it using that segment alone, while \method{} writes all ADs with full-video context.
Against READ, \method{} shows comparable results on segment-level CMD-AD CIDEr (33.99 \vs~33.7) and ROUGE-L.
However, READ does not support free-form generation, and video-level evaluation is not applicable.
READ is ahead on all MAD-Eval metrics (\eg~CIDEr 40.0 \vs~31.5), as it is trained on MAD-v2-Named.

\begin{table}[t]
\centering
\renewcommand{\arraystretch}{0.9}
\scriptsize
\setlength{\tabcolsep}{2pt}
\caption{\textbf{Model comparison on the REFRAMED challenge set} against contemporaneous work WWH~\cite{sterner2026whatwhenhow}.
\citet{sterner2026whatwhenhow} report both MILP and scheduler runs with Qwen3.5-27B and Gemini 3.1 Flash-Lite (FL).
\emph{Full video}: the method sees the whole video (\cmark) rather than only the AD interval (\xmark).
Baseline numbers are from WWH~\cite{sterner2026whatwhenhow}.
$^\dagger$Covers 7/10 movies and is given ground-truth AD placement.
SODA-M scores against reference ADs.
QEval is QA accuracy.
SODA-T and QEval-T check if the generated AD lies within \SI{10}{\second} of the reference AD.}
\vspace{-3mm}
\begin{tabular}{@{}lccccccc@{}}
\toprule
 & & \multicolumn{2}{c}{Gaps} & \multicolumn{2}{c}{SODA} & \multicolumn{2}{c}{QA} \\
\cmidrule(lr){3-4}\cmidrule(lr){5-6}\cmidrule(l){7-8}
Method & \shortstack{Full\\video} & CIDEr & METEOR & M & T & QEval & QEval-T \\
\midrule
\textcolor{gray}{Expert (human AD)} & \textcolor{gray}{--} & \textcolor{gray}{51.4} & \textcolor{gray}{20.1} & \textcolor{gray}{16.3} & \textcolor{gray}{81.0} & \textcolor{gray}{69.6} & \textcolor{gray}{61.2} \\
Random & -- & 1.3 & 4.4 & 4.0 & 27.1 & 34.1 & 2.3 \\
\midrule
DistinctAD~\cite{fang2025distinctad}$^\dagger$ & \xmark & 15.6 & 7.1 & 8.3 & 49.0 & 35.7 & 8.8 \\
Shot-by-Shot~\cite{xie2025shotbyshot}$^\dagger$ & \xmark & 16.3 & 7.0 & 8.0 & 53.0 & 39.9 & 17.0 \\
Qwen 3.5-27B & \cmark & 13.2 & 8.1 & 7.4 & 38.4 & 43.9 & 17.3 \\
Gemini 3.1 FL & \cmark & 19.0 & 8.2 & 7.9 & 36.0 & 42.3 & 16.4 \\
Qwen 3.5-27B + Sch.\ & \cmark & 14.0 & 7.1 & 7.2 & 47.6 & 43.3 & 21.8 \\
Qwen 3.5-27B + MILP & \cmark & 11.4 & 7.9 & 7.7 & 53.6 & 43.6 & 22.1 \\
Gemini 3.1 FL + Sch.\ & \cmark & 14.5 & 6.6 & 6.9 & 45.8 & 41.6 & 19.9 \\
Gemini 3.1 FL + MILP & \cmark & 13.6 & 8.4 & 8.0 & 55.7 & 45.9 & \second 25.5 \\
\midrule
\multicolumn{8}{@{}l}{\emph{TimelyAD (Qwen3.5-4B writer), trained on}} \\
\hspace{0.5em}CMD-AD (zero-shot) & \cmark & 17.9 & 7.1 & 9.7 & 47.1 & 43.9 & 22.4 \\
\hspace{0.5em}REFRAMED & \cmark & \second 28.9 & \first 10.6 & \first 10.9 & \first 61.1 & \first 47.4 & \first 27.4 \\
\hspace{0.5em}CMD-AD + REFRAMED & \cmark & \first 31.0 & \second 10.4 & \second 10.2 & \second 59.4 & \second 46.3 & \second 25.5 \\
\bottomrule
\end{tabular}
\label{tab:reframed}

\end{table}

\paragraph{REFRAMED.}
\cref{tab:reframed} compares \method{} with methods evaluated in WWH~\cite{sterner2026whatwhenhow} on the REFRAMED challenge set.
WWH prompts large/commercial models (Qwen 3.5-27B and Gemini 3.1 Flash-Lite) to describe each scene as a screenplay-style prose,
and uses these descriptions directly or selects, compresses and schedules them with an LLM scheduler or a MILP.
None are trained on professional ADs.
We report \method{} on different training sets.
Training on REFRAMED results in high scores with good margins across five of six metrics.
Training on both achieves highest CIDEr (31.0 \vs~19.0 for Gemini 3.1 FL, the best baseline) and second best on other metrics.
\method{} trained only on CMD-AD reaches 17.9 CIDEr, close to the above baseline, and exhibits higher SODA-M than every baseline.

\begin{table}[t]
\centering
\renewcommand{\arraystretch}{0.9}
\footnotesize
\tabcolsep=0.4mm
\caption{\textbf{MTG-AD test set.}
ZS denotes zero-shot evaluation of \method{} trained on CMD-AD only.
FT fine-tunes the model on MTG-AD dev set.
All columns, including the baselines' released outputs, are scored by us with the metrics and TTS of MTG~\cite{venugopalan2026mindgap}, using Gemini-3.8 Flash as the single judge.
GT: the human ADs scored in the same way.
$\approx$GT: close to the human AD is best, since neither more nor less narration is better by itself.}
\vspace{-3mm}
\begin{tabular}{@{}lcccc|cc|c@{}}
\toprule
Metric &
\shortstack{GPT\\5.2} &
\shortstack{Claude\\4.5} &
\shortstack{Qwen\\3.5-OP} &
\shortstack{Gemini\\3.5F} & \shortstack{Ours\\ZS} & \shortstack{Ours\\FT} & \textcolor{gray}{GT} \\
\midrule
Prioritization $\uparrow$ & 0.67 & 0.66 & \second 0.84 & \first 0.91 & 0.63 & 0.82 & \textcolor{gray}{0.88} \\
No Redundancy $\uparrow$ & 0.88 & 0.86 & 0.83 & 0.88 & \first 0.94 & \second 0.90 & \textcolor{gray}{0.91} \\
On-Screen Text $\uparrow$ & \first 0.62 & 0.59 & \second 0.60 & 0.57 & 0.51 & \first 0.62 & \textcolor{gray}{0.63} \\
Timeliness (s) $\downarrow$ & 19.33 & 14.19 & \second 3.35 & 3.42 & 7.55 & \first 2.89 & \textcolor{gray}{2.49} \\
Audio Overlaps (s) $\downarrow$ & 10.58 & 12.29 & 32.44 & \first 0.23 & 5.66 & \second 4.43 & \textcolor{gray}{6.54} \\
Audio Coverage $\approx$GT & \second 0.64 & 0.69 & 0.78 & 0.45 & \first 0.61 & 0.51 & \textcolor{gray}{0.58} \\
Avg.\ Silence (s) $\approx$GT & 14.28 & 9.97 & 9.19 & \first 4.38 & 2.10 & \second 3.18 & \textcolor{gray}{5.34} \\
\midrule
VideoA11y Descriptive $\uparrow$ & 3.79 & 3.76 & \second 3.95 & \first 4.05 & 1.65 & 3.39 & \textcolor{gray}{--} \\
VideoA11y Objective $\uparrow$ & 4.09 & 4.03 & \second 4.41 & 4.24 & 3.56 & \first 4.48 & \textcolor{gray}{--} \\
VideoA11y Accurate $\uparrow$ & 3.06 & 3.08 & \second 3.51 & \first 3.97 & 2.13 & 3.29 & \textcolor{gray}{--} \\
VideoA11y Clear $\uparrow$ & 3.56 & 3.58 & \second 4.04 & \first 4.14 & 1.84 & 3.75 & \textcolor{gray}{--} \\
\bottomrule
\end{tabular}
\vspace{-2mm}
\label{tab:mtg1col_g38}

\end{table}

\paragraph{MTG-AD.}
\cref{tab:mtg1col_g38} compares \method{} with the frontier models benchmarked by MTG~\cite{venugopalan2026mindgap},
all re-scored with a single judge (Gemini-3.8 Flash).
Zero-shot, \method{} benefits from access to dialogues and has the least redundancy (0.94).
Fine-tuned, its ADs are closest to their visual events (\SI{2.89}{\second} Timeliness), cover on-screen text well (0.62), and are the most objective (4.48).
Some speech overlap is expected as even the human ADs have \SI{6.5}{\second} overlap per video, \eg~as the TTS speed is slower than the narrator, or the transcript contains background speech or music which as dialogue.
Gemini-3.5 Flash almost avoids overlap, but also has least coverage, a model prompted to speak less naturally has less overlap.
ZS \method{} is closest to human AD in coverage.
Overall, we are excited that open fine-tuned models achieve performance comparable to large commercial ones.

\subsection{Ablations}
\label{sec:exp_ablations}
\begin{table}[t]
\centering
\renewcommand{\arraystretch}{0.9}
\footnotesize
\tabcolsep=0.6mm
\caption{\textbf{Ablations on CMD-AD} along two axes.
\emph{Design choice} removes or changes one aspect of TimelyAD.
\emph{Budget format} explores alternative ways of informing remaining time.}
\vspace{-3mm}
\begin{tabular}{l l cc cc}
\toprule
& & \multicolumn{2}{c}{Segment-level} & \multicolumn{2}{c}{Video-level} \\
\cmidrule(lr){3-4}\cmidrule(lr){5-6}
& & CIDEr & ROUGE-L & DVC@0.3 & ADQA \\
\midrule
1 & TimelyAD                     & \textbf{44.58} & \textbf{19.14} & \textbf{18.94} & 63.21 \\
\midrule
& \multicolumn{5}{@{}l}{\emph{Design choice}} \\
2 & w/o budget                   & 41.99 & 18.22 & 17.28 & 62.69 \\
3 & w/o look-ahead               & 40.08 & 18.25 & 17.69    & 63.04    \\
4 & w/o gap frames               & 37.56 & 17.68 & 17.23 & 58.71 \\
5 & w/o dialogue                   & 40.52 & 18.38 & 17.61 & \textbf{64.04} \\
6 & w/o dense descr.\ (gap frames) & 34.52 & 17.16 & 13.32 & 58.89 \\
7 & w/o dense descr.\ (all frames) & 37.53 & 17.92 & 13.09 & 59.73 \\
\midrule
& \multicolumn{5}{@{}l}{\emph{Budget format}} \\
8 & 1 s bins (5 tokens)          & 43.10 & 18.71 & 16.97 & 63.85 \\
9 & 0.2 s bins (21 tokens)       & 41.61 & 18.54 & 17.54 & 63.21 \\
10 & pre-word                     & 43.39 & 18.59 & 18.42 & 63.85 \\
11 & plain-text tags              & 38.83 & 18.14 & 16.62 & 62.65 \\
\bottomrule
\end{tabular}
\label{tab:ablations}

\end{table}

\paragraph{Design choice.}
\Cref{tab:ablations} evaluates each design choice of \method{} one at a time.
First, without \textit{time-budget tokens}, the performance suffers by 2.6 CIDEr and 1.7 DVC@0.3.
We analyze more aspects of the budget tokens in \cref{sec:exp_analysis}.
Without allowing the model to \textit{look ahead}, CIDEr drops by 4.5 points and DVC@0.3 by 1.3 (some qualitative examples in \cref{sec:app_lookahead}).
The \textit{gap frames} add detail that the dense descriptions miss. Without them, every metric drops, prominently, CIDEr by 7.0 and ADQA by 4.5. 
Removing the \textit{dialogue} while keeping timestamps lowers CIDEr by 4.1 but surprisingly raises ADQA.
The \textit{dense descriptions} matter most for CIDEr and DVC@0.3.
Replacing them with frames from the dialogue gaps costs 10.1 CIDEr and 5.6 DVC@0.3.
Giving the writer \textit{all frames} from the video recovers some scores. CIDEr rises by 3.0 but stays 7.1 below \method{}, ROUGE-L and ADQA rise a little, and DVC@0.3 is unchanged.
Dense descriptions, even with the same base model (Qwen3.5-4B) are helpful, especially for video-level metrics.
We see that \cref{tab:main_both} row 11 shows +3.0 DVC@0.3 and +1.9 ADQA against \cref{tab:ablations} row 7.

\paragraph{Budget format.}
The budget tokens are computed from the timing of the professional ADs during training.
At test time, the AD writer predicts them as it writes.
\cref{tab:ablations} rows 1 \vs~8, 9 show that
bins of \SI{0.5}{\second} (\method{}) seem to work best and coarser \SI{1}{\second} or finer \SI{0.2}{\second} bins both reduce CIDEr.
As each token gives the time left \emph{after} the coming word, the writer plans how long that word will take before writing it.
A \emph{pre-word} variant (row 10), whose token gives the time left \emph{before} the word, scores slightly lower on CIDEr, ROUGE-L and DVC@0.3. 
Finally, writing the budget as \textit{plain-text tags} (\eg~$b4+$, $b3.5$) instead of special tokens, increases the number of predicted tokens and results in -5.8 CIDEr and -2.3 DVC@0.3.
This validates our choice of special time-budget tokens inserted before the word at \SI{0.5}{\second} bins.

\section{Time Budget Analysis}
\label{sec:exp_analysis}

\begin{table}[t]
\centering
\renewcommand{\arraystretch}{0.9}
\scriptsize
\setlength{\tabcolsep}{3pt}
\caption{\textbf{Budget tokens and dialogue timing.}
TimelyAD with (\cmark) and without (\xmark) budget tokens on CMD-AD eval set and the REFRAMED challenge set video-level evaluation.
Metrics are described in \cref{sec:exp_analysis}.
$p$: two-sided paired permutation test.
Confidence intervals and more metrics are in Sec.~\ref{sec:app_budget_full} in the supplement.
}
\vspace{-3mm}
\begin{tabular}{@{}lcccccc@{}}
\toprule
Dataset & Budget & DVC@0.3$\uparrow$ & P@0.5$\uparrow$ & R@0.5$\uparrow$ & Overlap (s)$\downarrow$ & \#Ovl$\downarrow$ \\
\midrule
\multirow{3}{*}{\shortstack{REFRAMED\\challenge}} & \ding{55} & 18.35 & 28.50 & 29.26 & 1.07 & 1.46 \\
& \ding{51} & \textbf{24.30} & \textbf{39.02} & \textbf{31.50} & \textbf{0.79} & \textbf{1.16} \\
& $p$ & {\scriptsize $<$0.001} & {\scriptsize $<$0.001} & {\scriptsize 0.001} & {\scriptsize 0.098} & {\scriptsize 0.027} \\
\midrule
\multirow{3}{*}{CMD-AD} & \ding{55} & 17.28 & 18.38 & 23.69 & 1.34 & 1.42 \\
& \ding{51} & \textbf{18.94} & \textbf{22.42} & \textbf{26.01} & \textbf{1.19} & \textbf{1.19} \\
& $p$ & {\scriptsize 0.285} & {\scriptsize $<$0.001} & {\scriptsize 0.008} & {\scriptsize $<$0.001} & {\scriptsize $<$0.001} \\
\bottomrule
\end{tabular}
\vspace{-1mm}
\label{tab:budget_timing}

\end{table}

\begin{figure}[t]
\centering
\includegraphics[width=0.98\linewidth]{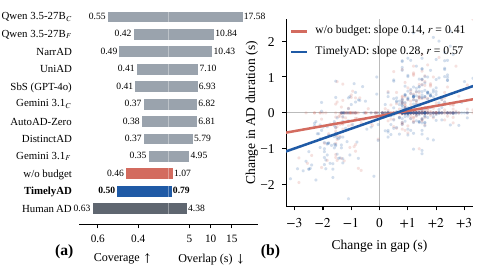}
\vspace{-3mm}
\caption{\textbf{Overlap, coverage and controllable verbosity on REFRAMED Challenge set.}
(a)~\textbf{Coverage}, the share of the silence between dialogue lines filled by AD, shows a trade-off with \textbf{overlap}, the amount of time where AD overlaps with dialogue (s).
SbS: Shot-by-Shot. 
Gemini or Qwen \textit{C / F}: 10-minute \textit{chunks} or the \textit{full movie}, ADs borrowed from WWH~\cite{sterner2026whatwhenhow}.
(b)~\textbf{Controllable verbosity.} Does a change in the dialogue gap lead to a change in AD content and duration?
With budget tokens the two axes are more correlated and AD duration is 2.0$\times$ more sensitive (best fit lines).}
\label{fig:combo_B}
\vspace{-2mm}
\end{figure}

We analyze how the budget tokens change what \method{} says and when.
Specifically, we measure
(i)~AD accuracy and dialogue overlap (\cref{tab:budget_timing}),
(ii)~the balance between overlap and filling the silence (\cref{fig:combo_B}a), and
(iii)~verbosity control, \ie, whether AD content and duration changes if we purposely modify time-to-next-dialogue (\cref{fig:combo_B}b, \cref{fig:teaser}C).

\paragraph{Budget vs. No Budget.}
The budget tokens \method{} predicts are accurate: 91.8\% fall in the same \SI{0.5}{\second} bin as the actual time left before the next dialogue line on CMD-AD.
To see how they help, \cref{tab:budget_timing} compares \method{} with and without budget tokens.
To measure placement, we report dense-captioning precision and recall at tIoU 0.5 (P@0.5, R@0.5), stricter than the 0.3 used for DVC@0.3.
On the REFRAMED challenge set, \method{} with budget tokens places ADs closer to where professional describers add them (+10.5 P@0.5)
and also improve the ADs themselves (+6.0 DVC@0.3).
On CMD-AD, the budget also improves placement (+4.0 P@0.5, +2.3 R@0.5), and it raises segment-level CIDEr by +2.6 (\cref{tab:ablations}).
To measure AD speech talking over dialogue, we compute Overlap (s), the amount of time AD speech overlaps dialogue following MTG~\cite{venugopalan2026mindgap}, and \#Ovl, the number of such overlaps longer than \SI{0.25}{\second}.
With budget tokens, \method{} has lesser overlap on both datasets
(\eg~$-$\SI{0.28}{\second} on REFRAMED).

\paragraph{Trade-off between overlap and coverage.}
A model can avoid talking over dialogue simply by saying less.
Models that fill more of the silence tend to overlap dialogue more.
Good ADs need a balance of both.
\Cref{fig:combo_B}a shows coverage, the share of the silence between dialogue lines filled by AD speech, next to overlap, as defined by MTG~\cite{venugopalan2026mindgap}.
On the REFRAMED challenge set, whose ADs are timecoded by hand and whose dialogue come from the official subtitles.
\method{} offers the best balance among the AD methods.
Every other method has overlapping dialogue for $5.0$-\SI{17.6}{\second} per video.
This includes the trimmed-clip methods (DistinctAD, AutoAD-Zero, UniAD, Shot-by-Shot and NarrAD), which are given the professional AD placement and still show overlap of $5.8$-\SI{10.4}{\second}.
\method{} overlaps for only \SI{0.79}{\second} while filling half of the silence (coverage 0.50).
Only Qwen 3.5 on 10-minute chunks covers more (0.55), but incurs \SI{17.6}{\second} overlap.
With budget tokens, \method{} fills more of the silence (0.50 \vs~0.46) while overlapping less ($0.79$ \vs~\SI{1.07}{\second}).
Thus, the budget tokens enable a better fit of the AD duration to its gap.

\paragraph{Controllable verbosity.}
Listeners differ in how much description they prefer~\cite{jiang2024context, natalie2024customization}, so we test whether AD content and duration changes when the available time is purposely changed.
On the REFRAMED challenge set, we move the next dialogue line so that the writer sees a shorter or longer gap, and measure whether the AD duration changes (\cref{fig:combo_B}b).
We shorten the gap when it is long, skipping cases where the shortened gap is still longer than the AD, and lengthen the gap when it is short.
With budget tokens, AD duration changes about twice as much as without (slope 0.28 \vs~0.14), and it follows the edit more consistently (correlation 0.57 \vs~0.41).
A small increase in the gap often leaves the AD unchanged, as it already fits.
Its duration grows only once the gap has grown substantially, explaining the zero-crossing of the best fit line at about \SI{+0.6}{\second}.
As the time changes, the writer adds or removes ADs and rephrases existing ADs.
An example is shown in \cref{fig:teaser}C, and more are in \cref{sec:app_verbosity}.
The budget is thus also a first step toward letting listeners choose how much description they hear, even if it is not yet a precise control.

\vspace{-1mm}
\section{Conclusion}
\label{sec:conclusion}
We propose \method{}, the first trained AD model that accounts for spoken time and writes all the ADs of a few-minute video in a single sequence.
Each AD benefits from context derived from the full video and its dialogue.
\method{} is made time aware by predicting time-budget tokens before every word to characterize the time-to-next-dialogue.
These time-budget tokens predict ADs that
fit better within the dialogue gaps,
overlap less with dialogue, and
fill more of the silence.
In fact, we observe that ADs are placed closer to where professionals put them and the time constraints also improve generation.
\method{} establishes a new state-of-the-art on CMD-AD and REFRAMED, achieves the best zero-shot performance on MAD-Eval, and is competitive with several frontier models on MTG-AD.
We hope our results encourage AD generation the way it is intended: on full videos and where descriptions fit the available time gap.

\begin{spacing}{0.9}
{\small
\paragraph{Acknowledgements.}
This work was supported by a research gift from Amazon Prime Video and Gemini credits by Google.
We thank all authors for sharing model outputs.
Thanks Dhruv Srivastava and Jayakrishnan Unnikrishnan for discussions and suggestions. 
Amazon did not direct or influence this research work and all work was done independent of any Amazon involvement.}
\end{spacing}

\section*{LLM Usage Statement}
We used Claude and ChatGPT to assist with language editing, grammar correction, and improving clarity across all sections of the paper. All AI-assisted text was subsequently reviewed and refined by the authors. Gemini also assisted us with selected parts of evaluation, as detailed in the respective sections. Research ideation, and experimental analysis were performed by the authors, and all reported experimental results and analysis were obtained using standard metric implementations.

{\small
\bibliographystyle{ieeenat_fullname}
\bibliography{bib/longstrings, bib/references}
}

\fi
\clearpage
\makeatletter
\ifsupponly
  \setcounter{page}{\getpagerefnumber{main:end}}\@ifundefined{c@linenumber}{}{\global\c@linenumber=\getrefnumber{main:end}\relax}
  \setcounter{figure}{\getrefnumber{main:fig}}\setcounter{table}{\getrefnumber{main:tab}}\setcounter{equation}{\getrefnumber{main:eq}}
\else
  \immediate\write\@auxout{\string\newlabel{main:end}{{\@ifundefined{c@linenumber}{0}{\the\c@linenumber}}{\thepage}{}{}{}}}
  \immediate\write\@auxout{\string\newlabel{main:fig}{{\the\c@figure}{}{}{}{}}}
  \immediate\write\@auxout{\string\newlabel{main:tab}{{\the\c@table}{}{}{}{}}}
  \immediate\write\@auxout{\string\newlabel{main:eq}{{\the\c@equation}{}{}{}{}}}
\fi
\makeatother
\appendix
\clearpage
\raggedbottom  %
\maketitlesupplementary

\noindent
This supplement accompanies the main paper.
We first trace a video from its input to the generated ADs, present qualitative examples and additional results, and provide details of the evaluation, implementation, and prompts. 
Videos of the generated ADs spoken over the original audio are on the project page, \url{https://katha-ai.github.io/projects/timelyad/}.

\vspace{2mm}
\noindent\textbf{Contents}\\[1mm]
\small
\noindent\hyperref[sec:app_worked]{\ref*{sec:app_worked}\quad From video to ADs: a worked example}\dotfill\pageref*{sec:app_worked}\\
\hspace*{1em}\hyperref[sec:app_dd_ex]{\ref*{sec:app_dd_ex}\quad Dense descriptions}\dotfill\pageref*{sec:app_dd_ex}\\
\hspace*{1em}\hyperref[sec:app_input]{\ref*{sec:app_input}\quad Input context of the AD writer}\dotfill\pageref*{sec:app_input}\\
\hspace*{1em}\hyperref[sec:app_sft]{\ref*{sec:app_sft}\quad Training targets with time-budget tokens}\dotfill\pageref*{sec:app_sft}\\
\hspace*{1em}\hyperref[sec:app_output]{\ref*{sec:app_output}\quad Generated ADs}\dotfill\pageref*{sec:app_output}\\
\hyperref[sec:app_examples]{\ref*{sec:app_examples}\quad Qualitative examples}\dotfill\pageref*{sec:app_examples}\\
\hspace*{1em}\hyperref[sec:app_videos]{\ref*{sec:app_videos}\quad Example videos}\dotfill\pageref*{sec:app_videos}\\
\hspace*{1em}\hyperref[sec:app_verbosity]{\ref*{sec:app_verbosity}\quad Controllable verbosity}\dotfill\pageref*{sec:app_verbosity}\\
\hspace*{1em}\hyperref[sec:app_lookahead]{\ref*{sec:app_lookahead}\quad Looking ahead}\dotfill\pageref*{sec:app_lookahead}\\
\hyperref[sec:app_results]{\ref*{sec:app_results}\quad Additional results}\dotfill\pageref*{sec:app_results}\\
\hspace*{1em}\hyperref[sec:app_budget_full]{\ref*{sec:app_budget_full}\quad Budget tokens: all metrics with confidence intervals}\dotfill\pageref*{sec:app_budget_full}\\
\hspace*{1em}\hyperref[sec:app_perception]{\ref*{sec:app_perception}\quad Perception model}\dotfill\pageref*{sec:app_perception}\\
\hyperref[sec:app_evaluation]{\ref*{sec:app_evaluation}\quad Evaluation details}\dotfill\pageref*{sec:app_evaluation}\\
\hspace*{1em}\hyperref[sec:app_full_movies]{\ref*{sec:app_full_movies}\quad Evaluation on full movies}\dotfill\pageref*{sec:app_full_movies}\\
\hspace*{1em}\hyperref[sec:app_eval]{\ref*{sec:app_eval}\quad Evaluation protocols of REFRAMED and MTG-AD}\dotfill\pageref*{sec:app_eval}\\
\hspace*{1em}\hyperref[app:overlap]{\ref*{app:overlap}\quad Measuring overlap and coverage}\dotfill\pageref*{app:overlap}\\
\hyperref[sec:app_impl_details]{\ref*{sec:app_impl_details}\quad Implementation details}\dotfill\pageref*{sec:app_impl_details}\\
\hyperref[app:prompts]{\ref*{app:prompts}\quad Prompts}\dotfill\pageref*{app:prompts}\\
\hyperref[sec:app_limitations]{\ref*{sec:app_limitations}\quad Limitations}\dotfill\pageref*{sec:app_limitations}
\normalsize

\section{From video to ADs: a worked example}
\label{sec:app_worked}
\label{sec:app_DD_example}

We follow one video through \method{}, the hospital scene from \textit{It Ends with Us} shown in \cref{fig:teaser}A and \cref{fig:method}. It is also Video 3 (\cref{sec:app_videos}).
The scene is a \SI{140}{\second} excerpt.
Lily sits in a hospital bed with Atlas beside her, before a doctor enters to examine her.
\Cref{sec:app_dd_ex} examines its dense descriptions, \cref{sec:app_input} the full input of the AD writer,
\cref{sec:app_sft} how the ground-truth ADs are turned into a target with time-budget tokens, and \cref{sec:app_output} the generated ADs.
For readability, we write the time-budget token $B_k$ of \cref{eq:budget} as \texttt{<B$k$>}.

\subsection{Dense descriptions}
\label{sec:app_dd_ex}
The perception model describes each shot in a separate call, with the prompts of \cref{sec:app_prompt_dd}.
To keep the descriptions consistent across shots, each call also receives the events of the four adjacent shots and the character bank, similar to AutoAD-Zero~\cite{xie2024autoadzero}.
For this scene, it writes 206 timestamped events.
\Cref{fig:app_dd} shows ten of them, five when the scene moves to the hospital and five when the doctor enters.
Cast members are named from the character bank, \eg~Lily Bloom and Atlas Corrigan.
Other people get a short description and an ID when they first appear, such as the doctor (1:06.5), and later shots reuse this ID.
In the input of the AD writer, each name is followed by this ID, \eg~\texttt{Lily Bloom [char\_lily\_bloom]}, so the writer can follow the characters across shots.
We omit these IDs in \cref{fig:app_dd,fig:app_input} for readability.

\begin{figure*}[t]
\centering
\input{suppl/examples/itends_dd_fig}
\vspace{-1mm}
\caption{\textbf{Dense descriptions} (excerpt) of the hospital scene of \cref{fig:teaser}A, without the registry IDs.
Each row is one event with its start time, as written by the perception model.
For the reader, we show a frame of the video at each event on the left.
The AD writer instead receives the gap frames between the descriptions (\cref{fig:app_input}).
``\ldots'' marks omitted events.}
\label{fig:app_dd}
\end{figure*}

\begin{figure}[t]
\begin{promptbox}
\rmfamily\footnotesize\raggedright
\input{suppl/examples/itends_input}  %
\end{promptbox}
\vspace{-2mm}
\caption{\textbf{Input of the AD writer} (abbreviated, without registry IDs) for the scene of \cref{fig:app_dd}. ``\ldots'' marks omitted lines.}
\label{fig:app_input}
\end{figure}

\subsection{Input context of the AD writer}
\label{sec:app_input}
The AD writer receives one prompt per video (\cref{fig:app_input}).
It starts with the task instruction (\cref{sec:app_prompt_writer}).
The character bank, the dense descriptions interleaved with gap frames, and the timed dialogue follow. 
For this scene, the input holds 206 events, 101 gap frames and 35 dialogue lines.
Each gap frame is labelled with its timestamp, so the writer can align it with the events and the dialogue.

\begin{figure}[!t]
\centering
{\small Target: professional ADs with time-budget tokens}
\begin{promptbox}
\begin{lstlisting}[style=suppl]
0:40.0 [AD] <B8>She <B8>tilts <B8>her <B8>head <B8>and <B8>looks <B8>at <B8>him.
0:42.5 [AD] <B8>He <B8>gazes <B8>back <B8>at <B8>her <B8>fondly.
0:45.0 [AD] <B8>She <B8>smiles <B8>briefly <B8>and <B7>looks <B7>away.
0:48.1 [AD] <B4>He <B3>glances <B3>at <B3>her <B2>tattoo.
0:50.7-0:52.1 [DIALOGUE] Is that what I think it is?
0:52.1 [AD] <B6>She <B5>nods.
0:55.7-0:56.8 [DIALOGUE] Yeah.
0:57.0 [AD] <B8>Atlas <B8>looks <B8>down <B8>at <B7>his <B7>hands.
1:02.3-1:04.9 [DIALOGUE] I wanna tell you something. I don't know if it's the right time...
1:05.0-1:06.3 [DIALOGUE] Sorry for the delay.
1:07.5-1:09.1 [DIALOGUE] Been really busy tonight.
1:08.9 [AD] <B2>A <B1>doctor <B0>sits.
1:10.5-1:13.3 [DIALOGUE] So, we have a certain examination for these situations.
\end{lstlisting}\end{promptbox}
{\small \method{} (free-form), with its predicted tokens}
\begin{promptbox}
\begin{lstlisting}[style=suppl]
0:39.2 [AD] <B8>Lily <B8>looks <B8>at <B8>him <B8>with <B8>a <B8>confused <B8>expression.
0:41.5 [AD] <B8>He <B8>stares <B8>at <B8>her <B8>with <B8>a <B8>soft <B8>look.
0:43.6 [AD] <B8>She <B8>smiles <B8>and <B8>nods.
0:45.2 [AD] <B8>Atlas <B8>looks <B8>down <B8>and <B8>then <B8>back <B8>at <B7>her.
0:50.7-0:52.1 [DIALOGUE] Is that what I think it is?
0:55.7-0:56.8 [DIALOGUE] Yeah.
0:56.8 [AD] <B8>He <B8>looks <B8>down <B8>at <B8>his <B8>hands.
0:58.4 [AD] <B7>He <B6>taps <B6>his <B5>thumb <B5>against <B4>his <B3>fingers.
1:02.3-1:04.9 [DIALOGUE] I wanna tell you something. I don't know if it's the right time...
1:05.0-1:06.3 [DIALOGUE] Sorry for the delay.
1:06.3 [AD] <B2>The <B1>doctor <B0>enters.
1:07.5-1:09.1 [DIALOGUE] Been really busy tonight.
1:10.5-1:13.3 [DIALOGUE] So, we have a certain examination for these situations.
\end{lstlisting}\end{promptbox}
\vspace{-2mm}
\caption{\textbf{Target and generated ADs} for part of the hospital scene.
Top: the professional ADs and dialogue with a time-budget token before every AD word (\cref{sec:app_sft}).
Bottom: the transcript that \method{} generates, choosing its own timings. Dialogue lines are copied from the input.}
\label{fig:app_target}
\label{fig:app_output}
\end{figure}

\subsection{Training targets with time-budget tokens}
\label{sec:app_sft}
To show what a training target looks like, we format the professional ADs and the dialogue of this scene in the same way as for the training videos (top of \cref{fig:app_target}).
Dialogue lines keep their start and end times, ADs keep their start times, and all lines are sorted by start time.
Before every AD word, we insert the time-budget token of \cref{eq:budget}, the time left before the next dialogue line once that word is spoken.
For example, the AD at 0:48.1 has \SI{2.6}{\second} until ``Is that what I think it is?'' at 0:50.7.
After ``He'' is spoken, 2 to \SI{2.5}{\second} remain, so the token is \texttt{<B4>}.
The tokens then count down to \texttt{<B2>} before ``tattoo''.
Word timings come from TTS, stretched to the duration the narrator took for CMD-AD (\cref{sec:app_impl_details}), or from ground-truth word level timings for REFRAMED.
MTG-AD gives only the start of each AD, so the AD lasts as long as Piper TTS takes at 1.2$\times$ speed, and each word gets a share of this time proportional to its number of characters.

\subsection{Generated ADs}
\label{sec:app_output}
The bottom of \cref{fig:app_target} shows the free-form output of \method{} for the same part of the scene.
\method{} chooses its own timings, so its ADs start at different times than the professional ones.
Most ADs fall in the long silences and get \texttt{<B8>} or \texttt{<B7>}.
Before ``I wanna tell you something.'' at 1:02.3, the tokens of the AD at 0:58.4 count down from \texttt{<B7>} to \texttt{<B3>}.
The gap between ``Sorry for the delay.'' and ``Been really busy tonight.'' lasts only \SI{1.2}{\second}.
Thus, \method{} writes a three-word AD, ``The doctor enters.'', with tokens \texttt{<B2>}, \texttt{<B1>} and \texttt{<B0>}.
This is the AD at 1:06 in \cref{fig:teaser}A.
The professional describer places a similar AD, ``A doctor sits.'', a little later.

\section{Qualitative examples}
\label{sec:app_examples}
We first show three videos of \method{}, and then look at two of its abilities in detail: controlling the AD length (\cref{sec:app_verbosity}) and looking ahead (\cref{sec:app_lookahead}).

\subsection{Example videos}
\label{sec:app_videos}
\begin{figure*}[!t]
\centering
\includegraphics[width=\textwidth]{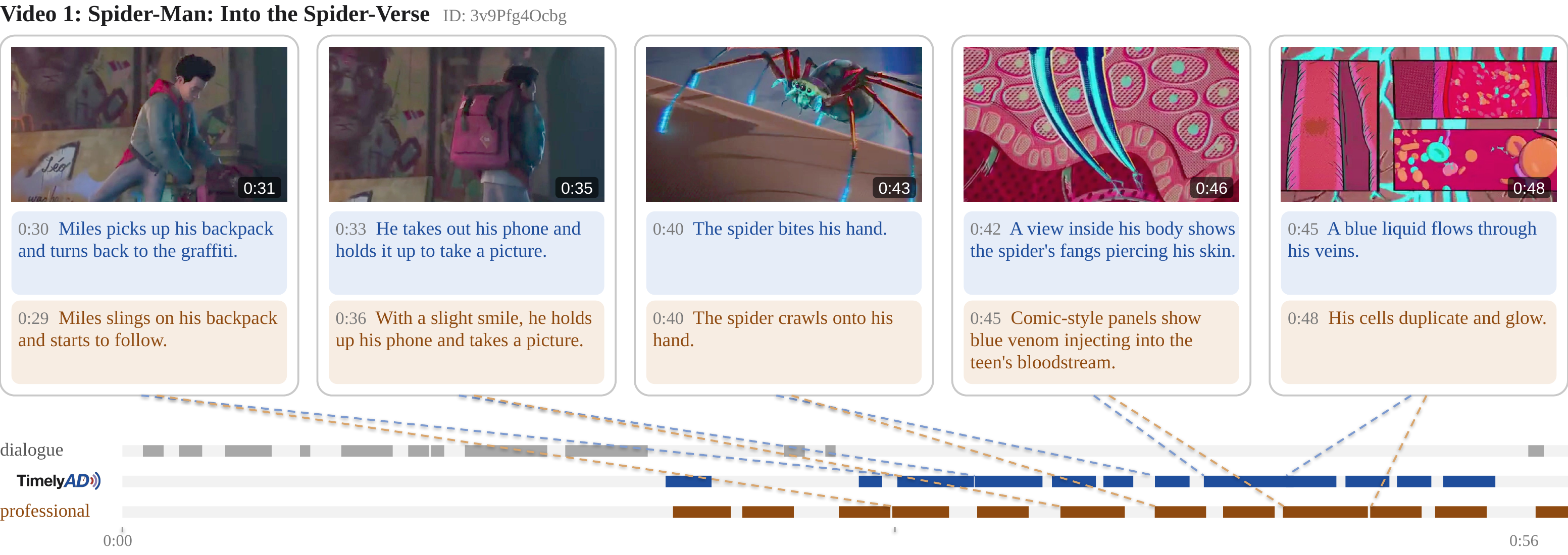}\\[2mm]
\includegraphics[width=\textwidth]{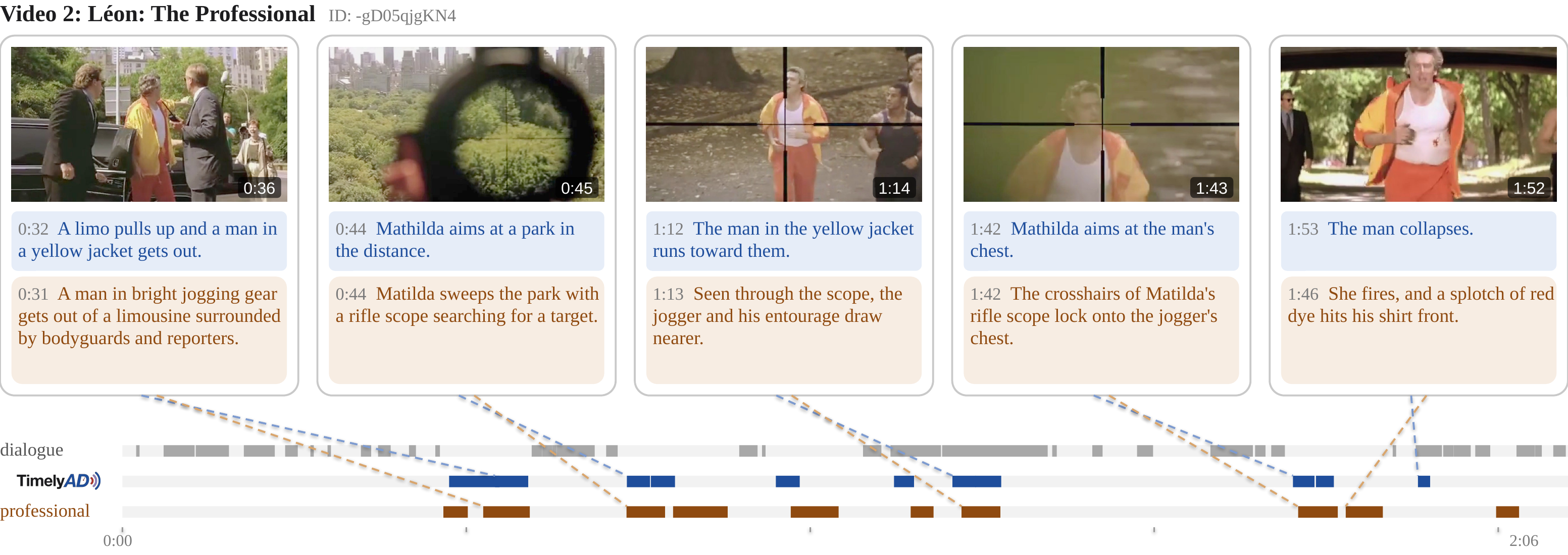}\\[2mm]
\includegraphics[width=\textwidth]{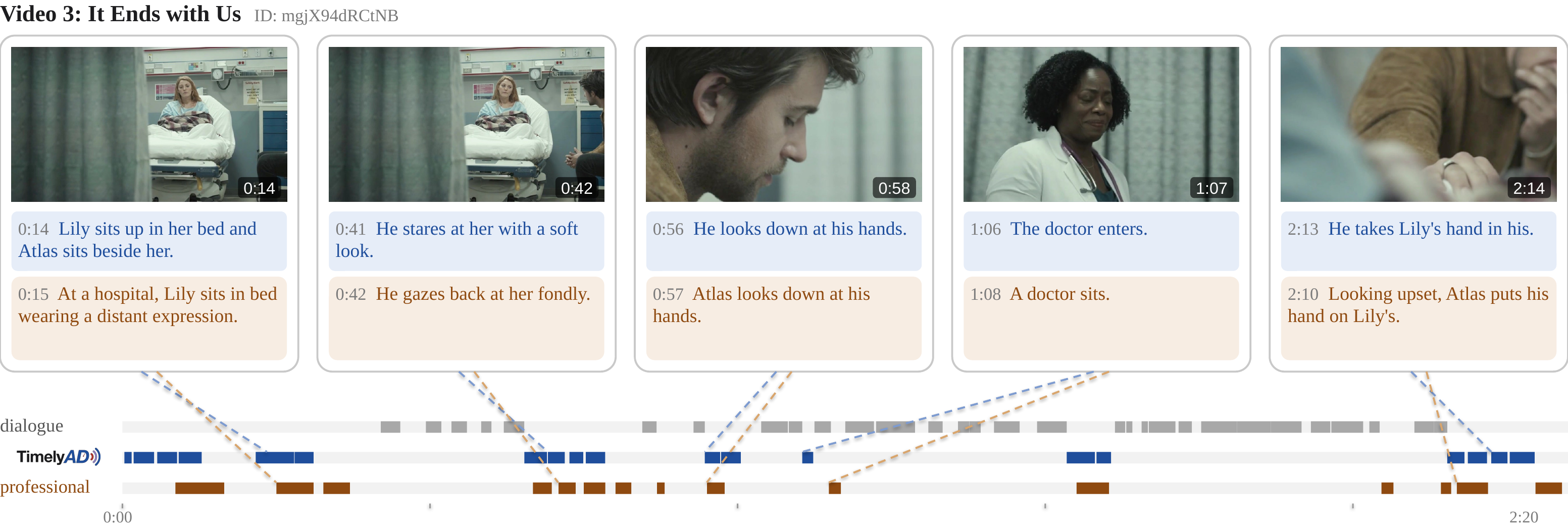}
\vspace{-4mm}
\caption{\textbf{Example videos} 1--3 of the project page. Top of each: five moments, with the free-form AD of \method{} (blue) and the professional AD (orange), each with its start time. Bottom: timeline of the whole video with the dialogue, the ADs of \method{}, and the professional ADs. Dashed lines link each moment to its ADs.}
\label{fig:app_videos}
\end{figure*}

The three videos are on the project page, \url{https://katha-ai.github.io/projects/timelyad/}.
In each video, the ADs of \method{} are read aloud with an off-the-shelf TTS model.
These are free-form outputs, so \method{} chooses where to place each AD.
\cref{fig:app_videos} shows five moments from each video with the professional AD closest in time.
We give the ID of each video, and of every example in this section, for reference.

\paragraph{Video 1: \textit{Spider-Man: Into the Spider-Verse}} has no dialogue between 0:28 and 0:55.
\method{} fills this \SI{27}{\second} stretch with eleven short ADs that follow Miles and the spider.
Similar to professional ADs, it describes the bite and the view inside his body, ``A view inside his body shows the spider's fangs piercing his skin.'' (0:42), and the venom spreading through his veins (0:45).

\paragraph{Video 2: \textit{L\'eon: The Professional}} shows Mathilda and L\'eon on a rooftop, aiming at a jogger in the park.
\method{} introduces the target as ``a man in a yellow jacket'' when he gets out of a limousine (0:32) and refers to him the same way later (1:12), so the listener can follow him through the scene.
The AD at 0:32 has \SI{3.2}{\second} until the next line, and its tokens count down from \texttt{<B5>} to \texttt{<B0>}.
However, \method{} misses why the man falls.
It writes ``The man collapses.'' (1:53), while the professional AD explains earlier that Mathilda fires and red dye hits his shirt (1:46).

\paragraph{Video 3: \textit{It Ends with Us}} is the hospital scene of \cref{fig:teaser}A and \cref{sec:app_worked}.
\method{} follows the quiet moments between Lily and Atlas, such as Atlas looking down at his hands while he waits (0:56), as the professional AD also does (0:57).
It also notes when the doctor enters (1:06), shortly before the professional AD ``A doctor sits.'' (1:08).
After the last dialogue line, \method{} closes the scene as Atlas takes Lily's hand (2:13), as the professional describer also does.

\begin{figure*}[t]
\centering
\includegraphics[width=\textwidth]{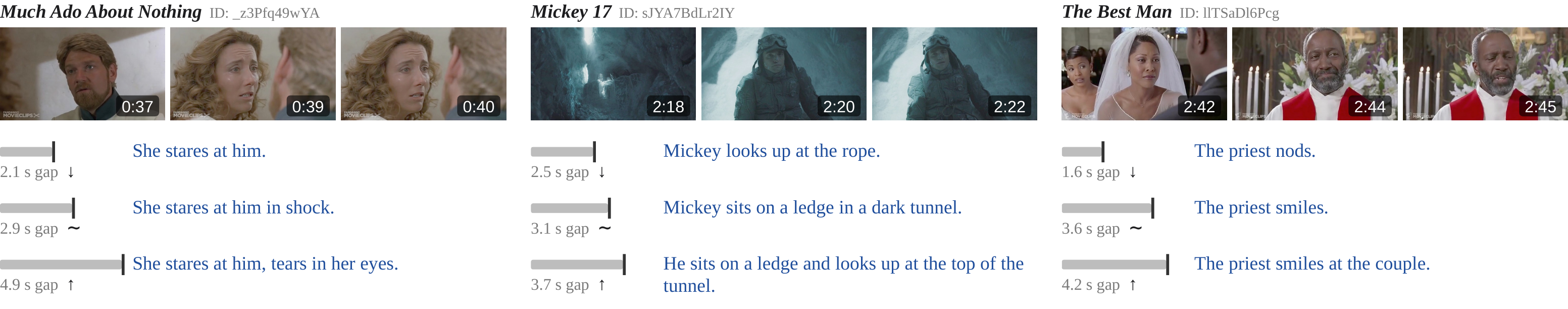}
\vspace{-5mm}
\captionof{figure}{\textbf{Controllable verbosity.} \method{} writes ADs at multiple levels depending on the dialogue gap provided.
$\sim$ marks the original time, $\downarrow$ a shorter one and $\uparrow$ a longer one. Frames are from the gap, with their time stamps.}
\label{fig:app_verbosity}
\end{figure*}

\subsection{Controllable verbosity}
\label{sec:app_verbosity}
Does the AD change when only the time until the next dialogue line changes? In other words, does \textit{when influence what and how}?
To test this, we shift the dialogue lines around a gap, so that the time from the AD start to the next line becomes shorter or longer.
We first generate ADs using the original dialogue timings to estimate their spoken durations.
We consider all gaps containing at least one AD. For gaps containing multiple ADs, we consider only the last AD.
Then, we decrease the available gap time by a factor for ADs whose spoken duration exceeds the median and increase it by a factor for shorter ADs.
Finally, we discard any shortening shift that leaves enough time for the original AD to fit, as such a shift is unlikely to necessitate rewriting.
With these edited gaps, we generate verbosity controlled ADs.

\Cref{fig:app_verbosity} shows three qualitative examples for verbosity control by \method{}.
In each, the AD stays on the same moment and every version fits in its time when spoken.

\paragraph{\textit{Much Ado About Nothing}}. Beatrice stares at Benedick with tears on her face.
With \SI{2.1}{\second}, \method{} writes only ``She stares at him.'' (\SI{0.9}{\second} spoken).
With \SI{2.9}{\second}, it adds that she is in shock (\SI{1.4}{\second}), and with \SI{4.9}{\second}, it describes the tears in her eyes (\SI{2.2}{\second}).

\paragraph{\textit{Mickey 17}}. Mickey has fallen into an ice crevasse and looks up toward its opening.
With \SI{2.5}{\second}, \method{} writes ``Mickey looks up at the rope.'' (\SI{1.2}{\second} spoken).
With \SI{3.1}{\second}, it describes where he is, ``Mickey sits on a ledge in a dark tunnel.'' (\SI{1.9}{\second}).
With \SI{3.7}{\second}, it combines both, ``He sits on a ledge and looks up at the top of the tunnel.'' (\SI{2.4}{\second}).

\paragraph{\textit{The Best Man}}. The priest smiles at the couple at the wedding.
\method{} writes ``The priest nods.'' for \SI{1.6}{\second} (\SI{1.0}{\second}), ``The priest smiles.'' for \SI{3.6}{\second} (\SI{1.1}{\second}), and adds ``at the couple'' for \SI{4.2}{\second} (\SI{1.5}{\second}).

\vspace{1mm}\noindent
Thus, \method{} uses the extra time for a detail of the same moment and drops it when the time is short.
\Cref{fig:combo_B}b measures this effect on gaps of the REFRAMED challenge set.

\subsection{Looking ahead}
\label{sec:app_lookahead}
\begin{figure*}[!t]
\centering
\includegraphics[width=\textwidth]{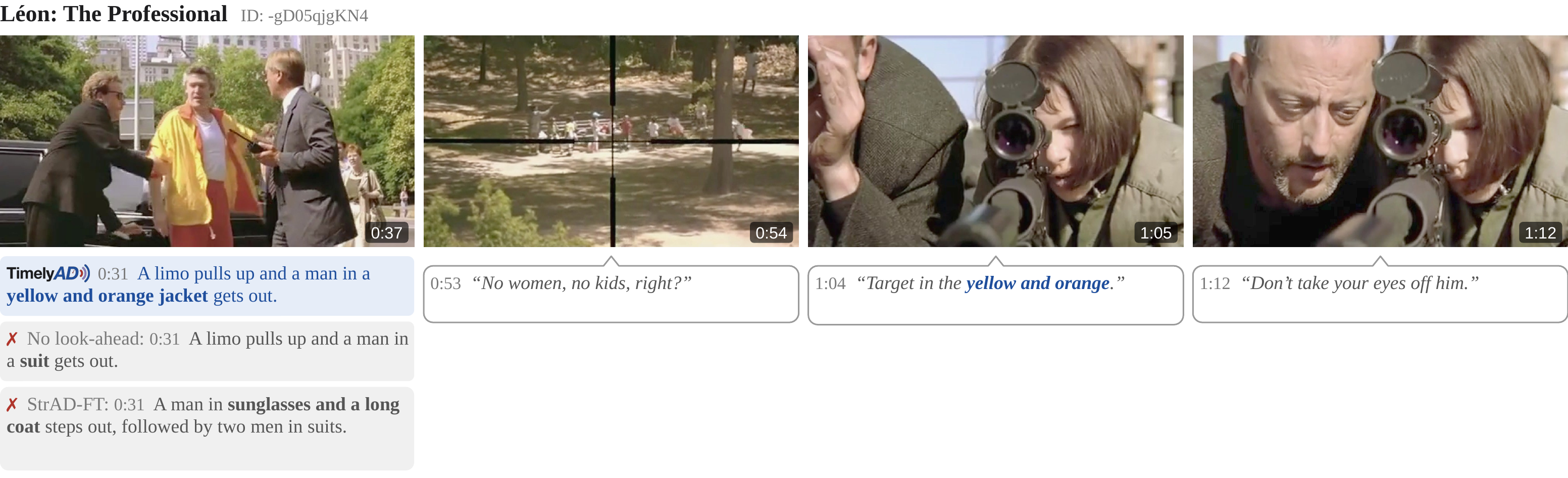}\\[2mm]
\includegraphics[width=\textwidth]{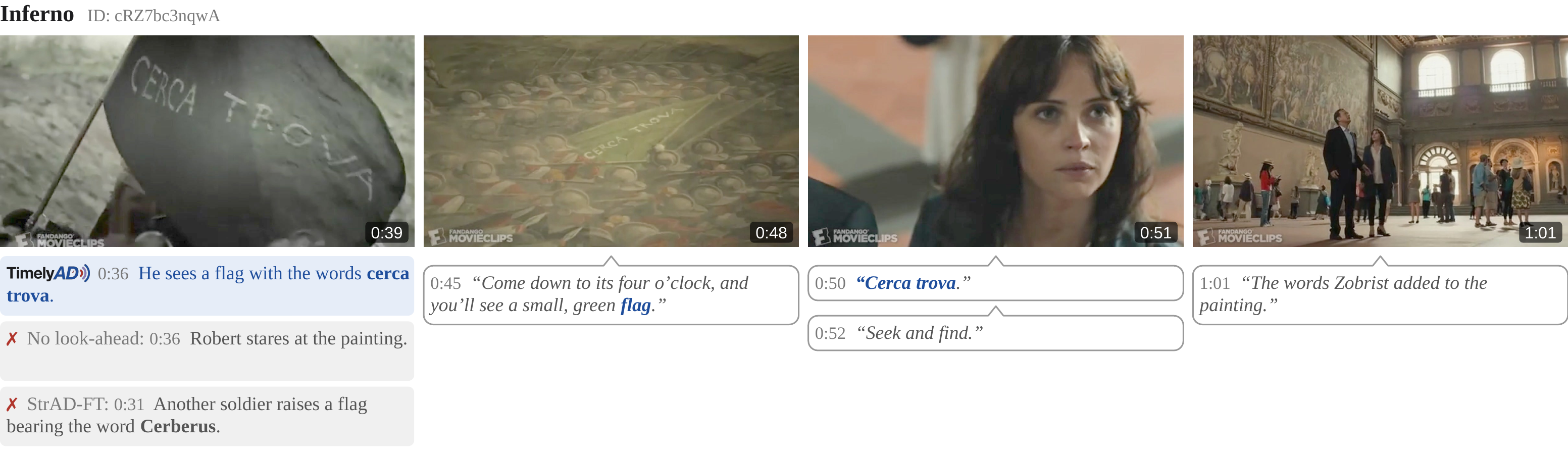}\\[2mm]
\includegraphics[width=\textwidth]{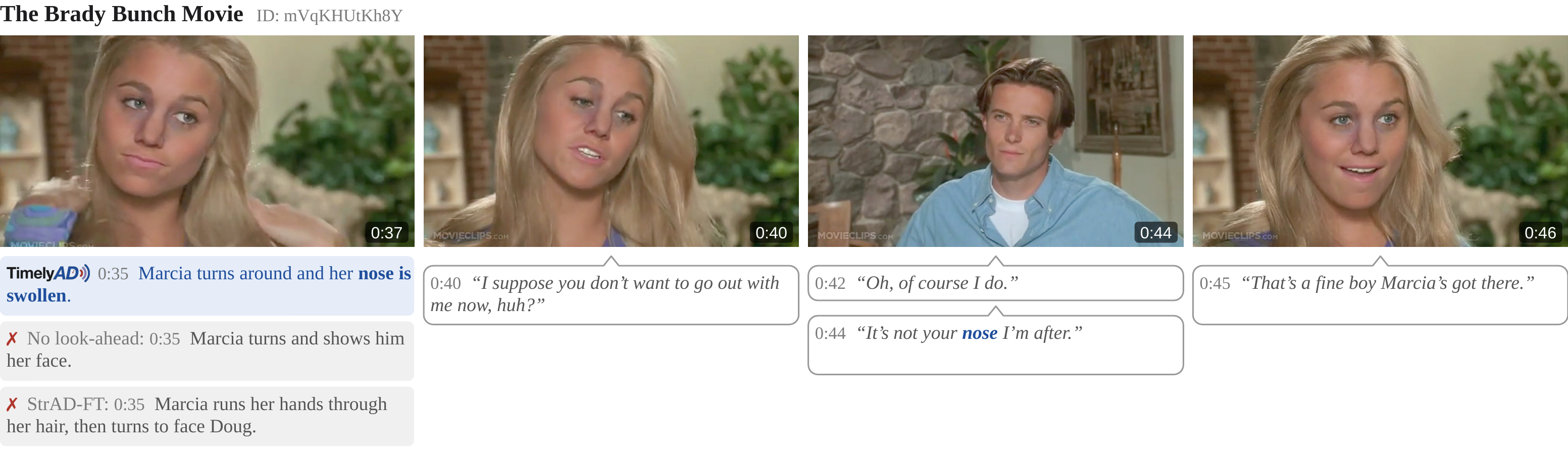}
\vspace{-5mm}
\caption{\textbf{Looking ahead.} Left: a frame at the AD, with the ADs of \method{}, \method{} without look-ahead and StrAD-FT.
Right: later dialogue lines that make the detail in bold matter.
Time stamps are in the video (M:SS).}
\label{fig:app_lookahead}
\end{figure*}

Some visual details become important only later in the scene, as with the blue pen in \cref{fig:teaser}B.
\Cref{fig:app_lookahead} shows three more such cases.
For each, we compare the AD of \method{} with 
(i)~\method{} variant without look-ahead, where the input is cut at the start of the next dialogue line (\cref{tab:ablations} row 3), and
(ii)~StrAD-FT~\cite{spravil2026strad}, which sees only the last few seconds of video.
\method{} and its variant write at the same start times.
StrAD-FT chooses its own timings, so we show its AD closest in time.

\paragraph{\textit{L\'eon: The Professional}} (Video 2). A man gets out of a limousine, and about half a minute later a dialogue line identifies him as the target by his clothes (``Target in the yellow and orange.'').
\method{} describes his yellow and orange jacket, while the no-look-ahead variant says he wears a suit and StrAD-FT describes sunglasses and a long coat.

\paragraph{\textit{Inferno}} The words on the flag, \textit{cerca trova}, are the clue that the characters discuss next.
\method{} reads them, StrAD-FT writes \textit{Cerberus}, and the no-look-ahead variant does not mention the flag.

\paragraph{\textit{The Brady Bunch Movie}} Marcia has a bruised nose, and she shows it to her date, Doug.
Doug's reply a few seconds later is about her nose (``It's not your nose I'm after.'').
\method{} describes the swollen nose, while the no-look-ahead variant only says that she shows her face and StrAD-FT describes her hair.

\vspace{1mm}\noindent
Note, we chose these examples because a later dialogue line refers to a detail in the AD.
The quantitative effect over the full eval set is in \cref{tab:ablations}.

\section{Additional results}
\label{sec:app_results}

\subsection{Budget tokens: all metrics with confidence intervals}
\label{sec:app_budget_full}
\label{sec:app_budget_ci}
\Cref{tab:budget_effect_full} adds 95\% bootstrap confidence intervals and paired permutation tests to \cref{tab:budget_timing}, together with precision and recall at tIoU 0.3 and the correlation $\rho_{\text{dur,gap}}$ between the spoken duration of an AD and the time to the next dialogue line.
With budget tokens, ADs are placed more precisely on both datasets (Precision@0.3: +4.51 on CMD-AD and +11.66 on REFRAMED), while recall at tIoU 0.3 stays close to the model without budget tokens.
Thus, the budget tokens give more accurate timings without dropping ADs that professional describers place.
In addition, $\rho_{\text{dur,gap}}$ rises on both datasets, so AD durations follow the available time more closely.

\begin{table*}[t]
\centering
\renewcommand{\arraystretch}{0.95}
\small
\setlength{\tabcolsep}{5pt}
\caption{\textbf{With and without budget tokens, with 95\% confidence intervals and $p$-values.}
Same dense descriptions are used in in both columns.
Brackets: 95\% bootstrap intervals (2{,}000 resamples); $\Delta$: budget minus no budget, paired over the same resamples; $p$: two-sided paired permutation test (10{,}000 permutations).
$\rho_{\text{dur,gap}}$: Spearman correlation between an AD's spoken duration and the time to the next dialogue line.
Overlap (s): seconds per video of AD speech over dialogue;
\#Ovl: number of such overlaps longer than 0.25\,s.
For CMD-AD, we resample videos and for REFRAMED challenge, we resample scene sequences.}
\label{tab:budget_timing_ci}
\vspace{-3mm}
\begin{tabular}{@{}lcccc@{}}
\toprule
Metric & \ding{55} No budget & \ding{51} Budget & $\Delta$ & $p$ \\
\midrule
\multicolumn{5}{@{}l}{\textbf{CMD-AD}} \\
\quad $\rho_{\text{dur,gap}}$ & 0.215 {\scriptsize[0.18, 0.25]} & 0.273 {\scriptsize[0.24, 0.30]} & +0.058 {\scriptsize[+0.03, +0.09]} & 0.001 \\
\quad DVC@0.3 & 17.28 {\scriptsize[14.13, 20.87]} & 18.94 {\scriptsize[16.17, 21.85]} & +1.66 {\scriptsize[-1.36, +4.48]} & 0.285 \\
\quad Precision@0.3 & 37.35 {\scriptsize[35.29, 39.42]} & 41.86 {\scriptsize[39.50, 43.98]} & +4.51 {\scriptsize[+2.82, +6.20]} & $<$0.001 \\
\quad Recall@0.3 & 46.15 {\scriptsize[43.85, 48.48]} & 45.12 {\scriptsize[42.71, 47.49]} & -1.03 {\scriptsize[-2.84, +0.71]} & 0.240 \\
\quad Precision@0.5 & 18.38 {\scriptsize[16.72, 20.13]} & 22.42 {\scriptsize[20.55, 24.26]} & +4.04 {\scriptsize[+2.21, +5.80]} & $<$0.001 \\
\quad Recall@0.5 & 23.69 {\scriptsize[22.00, 25.45]} & 26.01 {\scriptsize[24.28, 27.79]} & +2.32 {\scriptsize[+0.67, +4.09]} & 0.008 \\
\quad Overlap (s)$\downarrow$ & 1.34 {\scriptsize[1.13, 1.57]} & 1.19 {\scriptsize[1.00, 1.40]} & -0.17 {\scriptsize[-0.28, -0.07]} & $<$0.001 \\
\quad \#Ovl$\downarrow$ & 1.42 {\scriptsize[1.21, 1.64]} & 1.19 {\scriptsize[1.01, 1.38]} & -0.25 {\scriptsize[-0.36, -0.15]} & $<$0.001 \\
\midrule
\multicolumn{5}{@{}l}{\textbf{REFRAMED challenge}} \\
\quad $\rho_{\text{dur,gap}}$ & 0.301 {\scriptsize[0.28, 0.33]} & 0.367 {\scriptsize[0.34, 0.40]} & +0.066 {\scriptsize[+0.04, +0.09]} & 0.002 \\
\quad DVC@0.3 & 18.35 {\scriptsize[16.21, 20.60]} & 24.30 {\scriptsize[22.27, 26.48]} & +5.95 {\scriptsize[+3.94, +8.03]} & $<$0.001 \\
\quad Precision@0.3 & 59.15 {\scriptsize[56.76, 61.41]} & 70.81 {\scriptsize[68.61, 73.07]} & +11.66 {\scriptsize[+10.22, +13.17]} & $<$0.001 \\
\quad Recall@0.3 & 55.88 {\scriptsize[53.24, 58.58]} & 55.53 {\scriptsize[53.01, 58.02]} & -0.34 {\scriptsize[-1.75, +1.11]} & 0.655 \\
\quad Precision@0.5 & 28.50 {\scriptsize[26.76, 30.22]} & 39.02 {\scriptsize[37.01, 41.15]} & +10.52 {\scriptsize[+8.84, +12.17]} & $<$0.001 \\
\quad Recall@0.5 & 29.26 {\scriptsize[27.64, 30.78]} & 31.50 {\scriptsize[29.83, 33.16]} & +2.24 {\scriptsize[+0.97, +3.50]} & 0.001 \\
\quad Overlap (s)$\downarrow$ & 1.07 {\scriptsize[0.80, 1.38]} & 0.79 {\scriptsize[0.62, 0.99]} & -0.27 {\scriptsize[-0.60, +0.02]} & 0.098 \\
\quad \#Ovl$\downarrow$ & 1.46 {\scriptsize[1.19, 1.76]} & 1.16 {\scriptsize[0.95, 1.38]} & -0.30 {\scriptsize[-0.58, -0.05]} & 0.027 \\
\bottomrule
\end{tabular}
\label{tab:budget_effect_full}
\end{table*}

\subsection{Perception model}
\label{sec:app_perception}
\label{sec:app_scaling_full}
How much does perception matter?
We train the same AD writer (Qwen3.5-4B) on dense descriptions from different perception models (\cref{tab:scaling_full}).
Segment-level CIDEr improves with every increase in perception model size, from 32.42 with Qwen3.5-2B to 43.71 with Qwen3.5-27B.
Video-level metrics improve less regularly, \eg~DVC@0.3 is slightly lower with Qwen3.5-9B than with Qwen3.5-4B.
At the same size, Qwen3.8-27B gives the best CIDEr and DVC, while Qwen3.5-27B gives the best ADQA in both settings.
\method{} uses Qwen3.8-27B by default.

\textbf{Note that \cref{tab:main_both} compares \method{} to previous work on the same base models.
With matched models, \method{} outperforms all previous methods that narrate full videos, and a stronger perception model adds further gains.}
The Qwen3.5-4B row of \cref{tab:scaling_full} is the same model as \cref{tab:main_both} (row~11).
It uses the same perception model and writer as StrAD-FT (row~10), and it scores +6.0 DVC@0.3 and +2.8 ADQA over StrAD-FT at the video level.
Similarly, with \mbox{Qwen3-VL-8B} as perception model and writer, as in READ (row~7) and Cue2Narrate (row~8), \method{} (row~9) scores +8.9 CIDEr and +4.2 DVC@0.3 over Cue2Narrate.
At the segment level, \method{} matches READ on CMD-AD (CIDEr 33.99 vs.\ 33.7, ROUGE-L 17.14 vs.\ 17.5). Unlike \method{}, READ writes an AD for a given AD interval and does not predict when ADs occur, so video-level evaluation is not possible.
For READ, we report the numbers from their paper.
On MAD-Eval, READ is not comparable, as it trains on MAD-v2-Named, while \method{} is evaluated zero-shot.

\begin{table*}[t]
\centering
\renewcommand{\arraystretch}{0.9}
\small
\caption{\textbf{Perception, all metrics.} CMD-AD eval split, same AD writer (Qwen3.5-4B) in every row, only the perception model changes. DVC (mean): dense CIDEr averaged over tIoU 0.1--0.9.}
\vspace{-3mm}
\begin{tabular}{@{}l cccc ccc@{}}
\toprule
& \multicolumn{3}{c}{Segment-level} & & \multicolumn{3}{c}{Video-level} \\
\cmidrule(lr){2-4}\cmidrule(l){6-8}
Perception model & CIDEr & ROUGE-L & ADQA & & DVC@0.3 & DVC (mean) & ADQA \\
\midrule
Qwen3.5-2B  & 32.42 & 16.32 & 63.49 & & 13.37 & 8.46 & 60.94 \\
Qwen3.5-4B  & 36.92 & 17.86 & 65.72 & & 16.12 & 10.26 & 61.58 \\
Qwen3.5-9B  & 40.16 & 18.14 & 65.83 & & 15.56 & 10.21 & 61.88 \\
Qwen3.5-27B & 43.71 & \textbf{19.16} & \textbf{68.41} & & 16.75 & 11.05 & \textbf{64.71} \\
Qwen3.8-27B & \textbf{44.58} & 19.14 & 66.78 & & \textbf{18.94} & \textbf{11.90} & 63.21 \\
\bottomrule
\end{tabular}
\label{tab:scaling_full}
\end{table*}

\section{Evaluation details}
\label{sec:app_evaluation}
\vspace{-1mm}  %

\subsection{Evaluation on full movies}
\label{sec:app_full_movies}
\vspace{-1mm}  %
MAD-Eval and the REFRAMED challenge set consist of full movies.
As CMD-AD is our primary dataset, we evaluate these movies in the same setting of few-minute videos.
Therefore, we cut each movie into windows of about two minutes, close to the median length of CMD-AD videos (\SI{133}{\second}).
Each cut is placed within a dialogue gap, ensuring that no dialogue line is split.
Each $\sim\!2$ minute window is processed independently.
The predicted AD timestamps within each window are then offset by the window's global start time and concatenated to form a single AD track for the full movie.
For segment-level evaluation on MAD-Eval, the ground-truth AD start times inside each window are given to the writer, as in \textit{given-time} inference in \cref{sec:method_inference}.

\subsection{Evaluation protocols of REFRAMED and MTG-AD}
\label{sec:app_eval}
\vspace{-1mm}  %
On CMD-AD, segment-level ADQA scores the ADs written for the ground-truth AD slots, and video-level ADQA scores the free-form ADs at their predicted times.
On REFRAMED, we use the official evaluation code.
CIDEr and METEOR~\cite{banerjee2005meteor} compare the generated and reference ADs within each dialogue gap.
SODA-M and SODA-T~\cite{fujita2020soda} align the two AD sequences in time order before scoring them.
QEval is the share of multiple-choice questions, written from the reference ADs, that an LLM answers correctly from the generated ADs.
QEval-T further requires the answer to come from an AD close in time to the reference.
On MTG-AD, we use the official evaluation code with Gemini-3.8-Flash as the single judge (\cref{sec:exp_setup}).
For its timing metrics, ADs are spoken with Google Cloud TTS (voice \texttt{en-US-Neural2-C}) at 1.2$\times$ speed, following MTG~\cite{venugopalan2026mindgap}.

\subsection{Measuring overlap and coverage}
\label{app:overlap}
\vspace{-1mm}  %
CMD-AD aligns its ADs to YouTube clips automatically~\cite{han2024autoad3}, a method which REFRAMED found noisy for clips of a few minutes.
In contrast, the REFRAMED ADs were timecoded by humans to the nearest frame by a professional post-production company~\cite{sterner2026reframed}.
The precise AD timings in REFRAMED allow us to measure overlap and coverage for professional ADs for comparison with model outputs.
We measure overlap and coverage (\cref{fig:combo_B}a) on the REFRAMED challenge set, as both depend on precise timing.
The dialogue comes from the official subtitles, which were reviewed by hand~\cite{sterner2026reframed}.
As subtitles stay on screen longer than the line is spoken we use word timings, from the automatic transcript released with the dataset, to set each subtitle to run from its first to its last spoken word.
Each AD, including the professional one, is spoken with the same TTS system as MTG-AD (\texttt{en-US-Neural2-C} at 1.2$\times$ speed),
and it ends when the speech ends.
Overlap is the time AD speech overlaps dialogue.
Coverage is the share of silence between dialogue lines filled by AD speech.
Both are computed per scene sequence, the video unit of the REFRAMED challenge set, excluding the end credits, and then averaged.

\section{Implementation details}
\label{sec:app_impl_details}
\vspace{-1mm}  %

\paragraph{Word timings on CMD-AD.}
CMD-AD gives only the start and end time of each AD.
Therefore, we synthesize each AD once with Piper TTS at its natural speed and read the timing of each word from Piper's phoneme durations.
We then scale all word timings of the AD by one factor, so that the AD lasts exactly as long as the narrator took.
The narrator's duration is the end of the AD minus its start from the AudioVault timings in CMD-AD, we do not use the duration column of the CMD-AD annotations, as it is padded to at least \SI{2}{\second} \cite{han2024autoad3}.
Piper uses the voice \texttt{en\_US-lessac-medium} with its duration noise turned off, so an AD gets the same timings on every run.
Each word's time includes any pause after it, so a comma pause counts toward the word that carries the comma.
We scale the timings ourselves, not with Piper's speaking rate.

\paragraph{Budget bins.}
More than 85\% of the CMD-AD ground-truth ADs take at most \SI{4}{\second} to speak (median \SI{2.2}{\second}).
Thus, a budget above \SI{4}{\second} leaves room for most ADs, and we merge all longer budgets into the single $B_8$ token.

\paragraph{Shots and dense descriptions.}
Shots are detected with \texttt{ffmpeg}'s scene-change filter, with a minimum length of \SI{3}{\second} and a maximum of \SI{10}{\second}.
The perception model sees the target shot at 3 frames per second and its neighboring shots at 1 frame per second, with timestamps burnt into the frames.
For the main model, dense descriptions are generated by Qwen3.8-27B with FP8 weights at temperature 0.2, run with the vLLM inference engine.
Faces are matched to the portraits of the top-10 cast with InsightFace (ArcFace) and circled in the frames, as in AutoAD-Zero~\cite{xie2024autoadzero}.

\paragraph{Gap frames.}
Gap frames are sampled at 1 frame per second from every dialogue gap of at least \SI{1}{\second}, after extending the gap on each side by a quarter of its length.
Each frame is resized to $448{\times}252$ pixels, with at most 150 per video.

\paragraph{AD writer.}
The AD writer is Qwen3.5-4B, fine-tuned in LLaMA-Factory.
We apply LoRA~\cite{hu2022lora} (rank 32, $\alpha{=}64$, dropout 0.05) to all linear layers of the language model and keep the vision encoder frozen.
The nine budget tokens are added to the vocabulary.
Their embeddings are initialized from the embeddings of their text descriptions and are the only embedding rows that are trained.
We train with a learning rate of $10^{-4}$, a cosine schedule with 3\% warmup, and an effective batch size of 32 videos on four L40S GPUs,
in bf16 with gradient checkpointing and a maximum sequence length of 49,152 tokens.
We train for 460 steps.
It decodes greedily, up to 2,048 tokens.

\section{Prompts}
\label{app:prompts}
\label{sec:app_prompts}
\vspace{-1mm}  %
We give the prompts verbatim.
Text in braces is filled in for each video or shot.
\Cref{fig:prompt_dd_sys1,fig:prompt_dd_sys2} show the system prompt of the perception model, and \cref{fig:prompt_dd_shot} the prompt sent with the frames of each shot.
\Cref{fig:prompt_writer} shows the task instruction of the AD writer, followed by the character bank, dense descriptions, gap frames and dialogue (\cref{fig:app_input}).
\phantomsection\label{sec:app_prompt_dd}
\phantomsection\label{sec:app_prompt_writer}

\begin{figure*}[p]
\centering
\begin{minipage}[t]{\columnwidth}\begin{promptbox}
\rmfamily\fontsize{7.8}{9.1}\selectfont\raggedright
\input{suppl/prompts/dd_system_1a}
\end{promptbox}\end{minipage}\hfill
\begin{minipage}[t]{\columnwidth}\begin{promptbox}
\rmfamily\fontsize{7.8}{9.1}\selectfont\raggedright
\input{suppl/prompts/dd_system_1b}
\end{promptbox}\end{minipage}
\caption{\textbf{System prompt of the perception model} (part 1 of 2), verbatim. It is the same for every shot of a video.}
\label{fig:prompt_dd_sys1}
\end{figure*}

\begin{figure*}[p]
\centering
\begin{minipage}[t]{\columnwidth}\begin{promptbox}
\rmfamily\fontsize{7.8}{9.1}\selectfont\raggedright
\input{suppl/prompts/dd_system_2a}
\end{promptbox}\end{minipage}\hfill
\begin{minipage}[t]{\columnwidth}\begin{promptbox}
\rmfamily\fontsize{7.8}{9.1}\selectfont\raggedright
\input{suppl/prompts/dd_system_2b}
\end{promptbox}\end{minipage}
\caption{\textbf{System prompt of the perception model} (part 2 of 2), verbatim.}
\label{fig:prompt_dd_sys2}
\end{figure*}

\begin{figure}[!t]
\centering
\begin{promptbox}
\rmfamily\footnotesize\raggedright
\input{suppl/prompts/dd_shot}
\end{promptbox}
\caption{\textbf{Shot prompt of the perception model}, verbatim. It is sent with the frames of each shot.}
\label{fig:prompt_dd_shot}
\end{figure}

\begin{figure}[!t]
\centering
\begin{promptbox}
\rmfamily\footnotesize\raggedright
\input{suppl/prompts/writer_instruction}
\end{promptbox}
\caption{\textbf{Task instruction of the AD writer}, verbatim. It starts every input.}
\label{fig:prompt_writer}
\end{figure}

\section{Limitations}
\label{sec:app_limitations}
\vspace{-1mm}  %

\textbf{The writer does not hear the audio.} ADs complement the soundtrack. They should skip events the listener already hears, \eg a crowd applauding, but name the source of ambiguous sounds, \eg a whirring blender. Without non-speech audio, the writer can do neither. We leave adding non-speech audio to future work.

\paragraph{Full movies are processed in windows.}
\method{} writes the ADs of a few-minute video at once, not of a full movie.
On full movies, we cut the movie at dialogue gaps into windows of about two minutes and process each window independently (\cref{sec:app_full_movies}).
Thus, an AD cannot use what happened in earlier windows, \eg~a character introduced an hour before.

\paragraph{Looking ahead can spoil the narrative.}
The AD writer sees the whole window, which helps it mention what matters later, as with the blue pen in \cref{fig:teaser}. The same access can also make an AD reveal something before the film does, \eg calling a drink ``poison'' before a later line reveals that it is. We leave measuring and controlling such early reveals to future work.

\end{document}